\documentclass[11pt]{article}
\usepackage[preprint]{acl}
\usepackage{times}
\usepackage{latexsym}
\usepackage[T1]{fontenc}
\usepackage[utf8]{inputenc}
\usepackage{microtype}
\usepackage{inconsolata}
\usepackage{graphicx}
\usepackage{amsmath,amssymb}
\usepackage{booktabs}
\usepackage{makecell}
\usepackage{xcolor}
\usepackage{listings}
\usepackage{enumitem}
\makeatletter\@ifpackageloaded{lineno}{\BeforeBeginEnvironment{lstlisting}{\par\nolinenumbers}\AfterEndEnvironment{lstlisting}{\par\linenumbers}}{}\makeatother

\title{Agreement Is Not Alignment: Measuring Shared Divergence in\\ LLM Judge Panels}
\author{Aman Singh Thakur \\
  Amazon.com \\
  \texttt{amanzing@amazon.com} \And
  Rishi Vedula \\
  Amazon Web Services \\
  \texttt{rvedula@amazon.com}}

\begin{document}
\maketitle
{\renewcommand{\thefootnote}{}\footnotetext{Preprint.}}

\begin{abstract}
Panels of LLM judges increasingly evaluate model outputs, and agreement among the judges is often read as evidence that they track human judgment. Across seven benchmarks spanning chatbot preferences, summarization and machine translation, we find that six judges agree more with one another than with humans. %
 However, this gap cannot distinguish noisy human ratings from shared judge bias. We adapt Spearman's correction for attenuation, used before to compare two groups of human raters, into the Shared Judge Divergence Percentage (SDP), which estimates how much of the variation shared by judges is unexplained by human preference once independent noise among human raters is removed.

On five of the seven benchmarks, SDP finds that 19--48\% of the variation the judges share is not explained by human preference, assuming human raters share no systematic bias. %
 We test five common mitigation strategies intended to improve alignment with humans and find that none consistently reduces shared judge divergence across the tasks we test. Some increase it, while others improve agreement with humans without materially reducing it. %
 Our findings motivate measuring both human agreement and shared judge divergence: better agreement with humans does not necessarily mean less shared judge divergence.
\end{abstract}

\section{Introduction}\label{sec:intro}

LLM judges now stand in for human raters across model development: comparing model versions, ranking prompt variants and filtering training data, because humans are slower and costlier \citep{arxiv241116594}. To avoid relying on one model's quirks, teams increasingly use panels of judges from different families, and read agreement among them as a sign the panel tracks what humans want \citep{verga2024poll}. Panel agreement is cheap to measure; agreement with the humans the product serves is not, and the two can come apart.

\begin{figure}[t]
\centering
\includegraphics[width=\columnwidth]{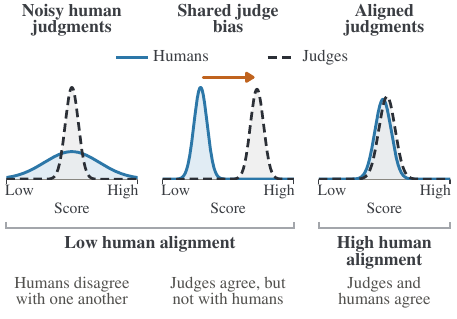}
\caption{Low judge--human agreement has more than one cause. Left: human raters disagree with one another, so no judge can agree with them well. Middle: the raters agree, but the judges share a pull away from them. Right: judges and humans agree.}
\label{fig:hero}
\end{figure}

Prior work finds that LLM judges agree more with one another than with human raters \citep{goel2025great,kim2025correlated,mukherjee2026geometry}. We ran a six-judge panel on seven public benchmarks and found the same: judges agree with each other more than with humans by 0.17--0.43 in Cohen's $\kappa$ (Table~\ref{tab:data_gap}). %
 The gap alone cannot say why. Noisy human raters widen it just as a bias the judges share would (Figure~\ref{fig:hero}).

\begin{table}[t]
\centering
\footnotesize
\setlength{\tabcolsep}{2.4pt}
\begin{tabular}{@{}lrccccc@{}}
\toprule
Benchmark & Items & Raters & $\kappa_{hh}$ & $\kappa_{jj}$ & $\kappa_{jh}$ & \makecell[cb]{Gap\\$\kappa_{jj}{-}\kappa_{jh}$} \\
\midrule
\multicolumn{7}{@{}l}{\emph{Pairwise}} \\
MultiPref & 1.5k & 4 & 0.27 & 0.75 & 0.32 & \textbf{0.43} %
\\
MT-Bench & 957 & 2--7 & 0.69 & 0.88 & 0.71 & \textbf{0.17} %
\\
\cmidrule{1-7}
\multicolumn{7}{@{}l}{\emph{Pointwise, binary}} \\
REALSumm & 26.4k & 3--4 & 0.72 & 0.85 & 0.64 & \textbf{0.21} %
\\
FRANK & 2.2k & 3 & 0.53 & 0.79 & 0.59 & \textbf{0.20} %
\\
\cmidrule{1-7}
\multicolumn{7}{@{}l}{\emph{Pointwise, numeric scale}} \\
pSQM & 2.0k & 3 & 0.08 & 0.43 & 0.11 & \textbf{0.32} %
\\
DialSumm. rel. & 1.4k & 3 & 0.24 & 0.53 & 0.29 & \textbf{0.24} %
\\
SummEval coh. & 1.6k & 3 & 0.39 & 0.59 & 0.35 & \textbf{0.24} %
\\
DialSumm. coh. & 1.4k & 3 & 0.38 & 0.62 & 0.39 & \textbf{0.23} %
\\
SummEval rel. & 1.6k & 3 & 0.30 & 0.47 & 0.28 & \textbf{0.19} %
\\
\bottomrule
\end{tabular}

\caption{Benchmarks and raw judge--human gap (six-judge panel). Raters: raters per item. $\kappa_{hh}$, $\kappa_{jj}$: mean Cohen's $\kappa$ over rater pairs and over judge pairs; $\kappa_{jh}$: mean over judges, one rater drawn per item; Gap: $\kappa_{jj}-\kappa_{jh}$%
. FRANK and REALSumm are binary; pointwise scores pass at $\geq$4. The gap is also positive on every other scored pointwise dimension (0.07--0.21; Table~\ref{tab:alldims}).%
}
\label{tab:data_gap}
\end{table}

We ask \textbf{how much of what LLM judges agree on is not human preference?} To answer it, we compute a meta-evaluation metric, the Shared Judge Divergence Percentage (SDP), from judge--judge, judge--human and human--human agreement. Like \citet{wong2021cross}, who compare two human rater groups, we correct for attenuation \citep{spearman1904}, so independent rater noise drops out. A bias every rater shared, however, would look to SDP like one every judge shared, so we assume raters share no bias of their own and check this on MultiPref, whose crowd and expert raters are independent (\S\ref{sec:specific}). %

We measure SDP on seven benchmarks where each item has several human ratings, and find that on five of them a substantial share of what the judges agree on is not human preference (Figure~\ref{fig:sdp}). %
 Common techniques for aligning judges with humans (pairwise comparison, shared checklists, threshold calibration, abstention, rubric rewrites) do not reliably lower it on the benchmarks where we test them, and some raise it while agreement with humans stays flat or falls (\S\ref{sec:remedies}). %

\textbf{Our contributions:}
\begin{itemize}[leftmargin=*,nosep]
\item \textbf{A measure of shared judge divergence.} SDP, the share of what judges agree on that human preference does not explain, corrected for noise in human labels; we check how accurately it is recovered in calibrated simulation (\S\ref{sec:index}).
\item \textbf{Measurements on seven benchmarks.} SDP is substantial on SummEval, MultiPref, DialSummEval, pSQM and REALSumm, small on MT-Bench (8\%) and at the margin on FRANK (3\%) (\S\ref{sec:results}).%
\item \textbf{A test of common mitigations.} Techniques practitioners use to align judges with humans do not reliably lower SDP, even when human agreement rises (\S\ref{sec:remedies}).
\end{itemize}

\section{Related Work}\label{sec:related}

\paragraph{LLM judges and human agreement.}
LLM judges are usually validated one at a time against human ratings \citep{zheng2023judging,thakur2024judging,bavaresco2025llms}. They carry position, length and self-preference effects \citep{wang2024large,koo-etal-2024-benchmarking,ye2024justice,dubois2024length}. Their errors grow more alike as models grow more capable, even across families \citep{goel2025great,kim2025correlated}, which leaves a panel far fewer effective votes than judges \citep{kohli2026nine,hossain2026agreement}; effective votes, however, measure redundancy among judges, not divergence from humans. Judges can also agree with each other and still disagree with humans \citep{norman2026reliability,tiwari2026consistency}. \citet{mukherjee2026geometry} examine the judge--judge, judge--human and human--human triple against a matched human reference. We estimate one disattenuated quantity from that triple: the share of the judges' common variance that humans do not share (Appendix~\ref{app:results}).

\paragraph{Panels and common mitigations.}
Juries from disjoint model families \citep{verga2024poll}, councils \citep{arxiv240608598} and consensus-weighted votes \citep{arxiv260603650} count on errors cancelling. \citet{balasubramanian2026dependence} model dependence among votes, and \citet{zhao2026care} shared confounders such as verbosity; votes alone, however, cannot tell a shared bias from signal (Appendix~\ref{app:derivation}). Other mitigations change what the panel does: pairwise comparison \citep{liu2024pairs}, shared rubrics, which can lift consensus but not agreement with humans \citep{han2026agreement}, criteria tuned against human labels \citep{liu2024calibrating}, calibration to human preferences \citep{cai2026dial}, and abstention or escalation \citep{geifman2017selective,jung2025trust}. We score them on SDP and on agreement with humans (\S\ref{sec:remedies}).

\paragraph{Measurement foundations.}
Human disagreement carries signal \citep{plank2022problem} and caps how far a judge can agree with one rater; judge validation treats it as a bar to clear \citep{calderon2025alt} or a stratifier \citep{elangovan2025}. Spearman's correction for attenuation \citeyearpar{spearman1904}, on tetrachoric correlations \citep{pearson1900}, removes the cap. \citet{wong2021cross} divide the $\kappa$ between two replications of a human rating task by the square root of their reliabilities and read it as a disattenuated correlation. SDP is one minus its square, on tetrachoric correlations, for a judge panel against individual raters. We add a variance-share reading (Appendix~\ref{app:derivation}) and estimators for answer order and rater thresholds. In multitrait--multimethod terms \citep{campbell1959}, the judges' shared feature is a method factor. Concurrent work \citep{sunkavalli2026} models judges' shared error with a single common factor and estimates its correlation with an anchor's error; its model-adequacy diagnostics and treatment of contaminated anchors bear on the same validity questions as our one-factor check and bound (Appendix~\ref{app:identify}). SDP estimates a variance share instead of that correlation.

\section{Measuring Divergence Between LLM Judges and Humans}\label{sec:index}

\subsection{Latent correlations}\label{sec:latent}

Raters set different bars: two experts can rank summaries identically yet split between a generous bar and a strict one, dragging Cohen's $\kappa$ \citep{cohen1960} down. The tetrachoric correlation \citep{pearson1900} factors the bar out: rater $r$'s pass/fail label $y_{ir}$ on item $i$ comes from a hidden quality score $u_{ir}$ cut at that rater's own bar $\tau_r$, and $\rho$ is the correlation between two raters' hidden scores,
\begin{equation}
y_{ir} = \mathbf{1}[u_{ir} > \tau_r], \quad
\begin{pmatrix} u_{ir} \\ u_{is} \end{pmatrix} \sim \mathcal{N}\!\left(\mathbf{0}, \begin{pmatrix} 1 & \rho \\ \rho & 1 \end{pmatrix}\right).
\label{eq:threshold}
\end{equation}
A noisy rater still correlates less with everyone; only the bar is removed. Polychoric correlation \citep{olsson1979} extends this to more than two categories (Appendix~\ref{app:measuring-latent} shows how we compute it from the labels).

\subsection{Shared Judge Divergence Percentage}\label{sec:model}\label{sec:identify}

SDP averages these tetrachoric correlations ($\rho$) over judge pairs ($\rho_{jj}$), judge--rater pairs ($\rho_{jh}$) and rater pairs ($\rho_{hh}$), then applies Spearman's correction for attenuation \citep{spearman1904}:
\begin{equation}
\mathrm{SDP} = 100\,(1-\rho^{*2}), \qquad \rho^* = \frac{\rho_{jh}}{\sqrt{\rho_{jj}\,\rho_{hh}}}.
\label{eq:fraction}
\end{equation}
If judges and humans read the same thing, $\rho_{jh}$ is as high as each side's consistency ($\rho_{jj}$, $\rho_{hh}$) allows and $\rho^* = 1$. Noisier raters lower $\rho_{jh}$ and $\rho_{hh}$ together and leave SDP alone, while a bias every judge shares leaves $\rho_{hh}$ alone and lowers $\rho_{jh}$ relative to $\sqrt{\rho_{jj}\rho_{hh}}$; that separates the two cases of Figure~\ref{fig:hero}. SDP needs at least two human labels per item.

Under a latent-factor model in which each judge reads the human signal plus one shared feature with the same weights, SDP is the percentage of the judges' reliable common variance due to that feature (Appendix~\ref{app:derivation}); outside that model the reading is approximate (Appendix~\ref{app:stress}). It is not the share of wrong verdicts. All of this assumes the raters share no bias of their own. If every rater disliked bulleted answers, for example, $\rho_{hh}$ and SDP would both rise even though no judge had changed; raters who partly share the judges' feature instead push SDP down (bound in Appendix~\ref{app:identify}, Eq.~\ref{eq:bound}). \S\ref{sec:specific} tests the assumption on MultiPref, whose crowd and expert raters are independent.

\label{sec:estimation}\label{sec:validation}SDP depends on how judge and human labels are prepared: pairwise judges see each pair in both answer orders, and benchmarks with several raters must decide how to combine them. To check which choice recovers SDP faithfully, we simulate MT-Bench, MultiPref and SummEval, each with its own design: a threshold model calibrated to the real items and raters per item, each judge's pass and order-flip rates, and judge--judge and human--human agreement. We plant a known amount of shared judge bias, setting the true SDP from 0 to 50\%, while holding the judges' total agreement fixed, with 1,000 replicates per setting.%

\begin{figure}[t]
\centering
\includegraphics[width=\columnwidth]{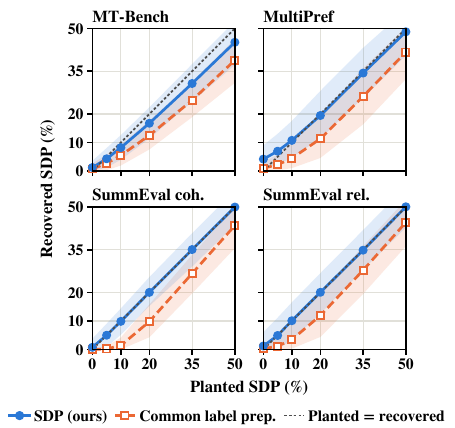}
\caption{Planted vs.\ recovered SDP in simulations matched to MT-Bench, MultiPref and SummEval (shaded: 95\% of 1,000 runs; Appendix~\ref{sec:calibrated}). Standard preparation drops order flips as ties (pairwise) and pools raters (pointwise); ours uses one random answer order per judge and keeps each rater's labels separate.}
\label{fig:sim}
\end{figure}

Two common label-preparation steps (Appendix~\ref{app:estimators}) recover only about half of a planted 20\% SDP: counting a pairwise verdict that flips when the answers are swapped as a tie and dropping it, and treating labels from different raters as if one rater gave them. Using one randomly chosen order per judge and keeping each rater's labels separate recovers most or all of it (Figure~\ref{fig:sim}; Appendix~\ref{sec:calibrated}). We use these steps for all main results except FRANK and REALSumm. Their raters are anonymous, so we cannot account for each rater's own pass bar; in simulation, ignoring rater bars made SDP read low (Figure~\ref{fig:sim}, Appendix~\ref{app:estimators}).%

\section{Experimental Setup}\label{sec:measurements}\label{sec:data}\label{sec:setup-data}\label{sec:setup-judges}\label{sec:setup-apply}

We chose seven public benchmarks that give every item several human ratings and cover the two common ways judge panels are used: picking the better of two chat responses (pairwise) and scoring a single output, here summaries and translations (pointwise). MT-Bench \citep{zheng2023judging} and MultiPref \citep{miranda2024hybrid} are pairwise. From MT-Bench we keep every item with both responses and two or more raters%
; from MultiPref we draw a category-stratified subsample (1,500 of 7,017 usable comparisons)%
. MultiPref has four human raters per item, two crowd and two expert%
. SummEval \citep{fabbri-etal-2021-summeval} scores news summaries pointwise; we use only the expert coherence and relevance scores: consistency and fluency pile up at 5, and the crowd scores barely track the experts, too little agreement for SDP to measure (raw gaps for all dimensions in Table~\ref{tab:alldims})%
. DialSummEval \citep{gao2022dialsummeval} scores chat summaries the same way. WMT20 pSQM \citep{freitag2021experts} has three professional translators score Chinese--English news translations from 0 to 6; we take every segment of whole documents from three systems (2,010 segments) and pass at $\geq$4; like the translators, judges see the whole source document and its translation, with the segment to score marked%
. Two benchmarks are binary: in FRANK \citep{pagnoni-etal-2021-understanding} three annotators mark factual errors in 2,246 news summaries, and in REALSumm \citep{bhandari-etal-2020-evaluating} each reference summary is split into short facts, and three or four crowd workers mark whether each of 2,500 system summaries contains each fact (26,400 summary--fact pairs)%
.

The main panel has six judges: Claude Sonnet 4.5 \citep{anthropic2025sonnet45} and Claude Haiku 4.5 \citep{anthropic2025haiku45}, GPT OSS 120B and GPT OSS 20B \citep{openai2025gptoss}, Mistral Large \citep{mistral2024large2} and Nova Pro \citep{amazon2024nova}, all at temperature 0%
. Except on DialSummEval and pSQM, each judge also reports a 0--100 confidence with its verdict, used by the confidence-weighting and abstention mitigations of \S\ref{sec:remedies}; prompts are in Appendix~\ref{app:protocol}.

We report three metrics. The raw gap between judge--judge and judge--human agreement, $\kappa_{jj}-\kappa_{jh}$, is in Cohen's $\kappa$, with one human rater drawn per item. SDP (Eq.~\ref{eq:fraction}) is the share of the judges' agreement that human preference does not explain; we give it a 95\% bootstrap interval and call it detected when the interval's lower end is above zero. For \S\ref{sec:remedies}, we also measure $\kappa_{vh}$, Cohen's $\kappa$ between the panel's majority vote and one drawn rater.

\section{Main Results}\label{sec:results}

\subsection{Judges agree more with each other than with humans}\label{sec:gap}

On every benchmark the six judges agree with each other more than with humans (Table~\ref{tab:data_gap}), by 0.17--0.43 in Cohen's $\kappa$, and every interval excludes zero%
\ (ties kept: Appendix~\ref{app:dualorder}). But the gap alone cannot tell whether it comes from noise among the human raters or from a bias the judges share. pSQM's gap of 0.32, for example, could come from noisy labels alone ($\kappa_{hh}$ = 0.08)%
. \S\ref{sec:howmuch} separates the two.

\subsection{How much of that agreement is shared divergence}\label{sec:howmuch}

\begin{figure}[t]
\centering
\includegraphics[width=\columnwidth]{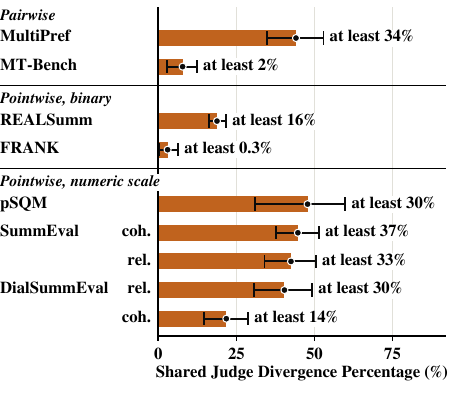}
\caption{SDP, the share of the judges' agreement that human preference does not explain, by benchmark with 95\% bootstrap intervals (six-judge panel; \S\ref{sec:estimation}). Each bar whose interval clears zero is labelled with that interval's lower end, rounded down. Latent correlations: Table~\ref{tab:latent_rho}.}
\label{fig:sdp}
\end{figure}

Figure~\ref{fig:sdp} plots SDP for each benchmark with its 95\% interval. SDP is 42.5\% (relevance, the planned main cell) and 44.7\% (coherence) on SummEval, and 40.4\% and 21.8\% on DialSummEval%
, at least 14\% in every case%
. On pSQM it is 47.8\% [31.0, 59.9]: the translators' noise that leaves its raw gap ambiguous does not explain the divergence away%
. MultiPref reads 44.1\% [34.8, 52.9]%
. REALSumm reads 18.8\% [16.3, 21.7] although its raters agree closely ($\kappa_{hh}$ = 0.72)%
.

On MT-Bench and FRANK, shared judge divergence is small: SDP is 7.8\% [2.9, 12.4] and 3.0\% [0.3, 6.4], the latter at the margin of detection. %
On both, judges agree with humans about as closely as humans agree with each other ($\rho_{jh}$ 0.83 against $\rho_{hh}$ 0.88 and 0.75; Table~\ref{tab:latent_rho}), so FRANK's gap, as large as SummEval relevance's, is mostly rater noise, and its SDP is at most 7\%.%

These values hold up under other choices: counting order flips as ties, drawing raters at random or using $\kappa$ instead of latent correlations keeps SDP at 32--63\% on MultiPref and SummEval (Table~\ref{tab:robustness}), and with the rater-aware estimator SummEval holds at every cut from $\geq$3 to $\geq$5; DialSummEval and pSQM move with the cut, though ordinal SDP on the full scale detects all five pointwise cells (31--46\%; Appendix~\ref{app:ordinal})%
. Binary $\kappa$ reads 5--24 points higher (Appendix~\ref{sec:ideal})%
. Neither response length (Appendix~\ref{app:see}) nor same-family judges explain the divergence: with one judge per family SDP moves at most 8 points and every substantial detection stays (Appendix~\ref{app:results}).%

\subsection{Is the divergence specific to the judges?}\label{sec:specific}

SDP cannot tell a bias the judges share from one the raters share (\S\ref{sec:identify}), so we run the same test on a second group of humans: we treat MultiPref's crowd raters as a panel and score them against the experts. A bias only the experts held would make the crowd look divergent too. On all 1,500 items the crowd's SDP is 18.8\% [0.0, 39.0] and the judges' 46--50\%, and paired item for item the judges' is 27--32 points higher (lower ends 7.4 and 12.2; Appendix~\ref{app:human}). The judges diverge from the experts more than a second human group does, but this control has little power and cannot see a bias crowd and experts share.%

\section{Do Common Mitigations Reduce Shared Judge Divergence?}\label{sec:remedies}

\begin{figure}[t]
\centering
\includegraphics[width=\columnwidth]{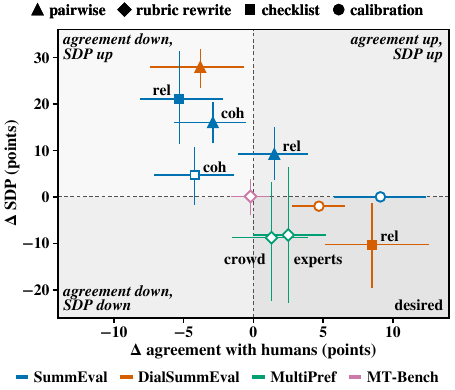}
\caption{Each mitigation's effect on SDP ($y$) and on agreement with humans ($x$), relative to a paraphrase of the original instruction (six-judge panel, held-out items, 95\% paired bootstrap intervals). Agreement: percentage points of unanimous-rater items on which the panel majority matches the raters. Solid markers: the change in SDP is detected (its interval excludes zero); hollow markers: not detected. Values: Table~\ref{tab:fixes}.}
\label{fig:fixes}\label{fig:critic}
\end{figure}

We test standard mitigations in three groups, scoring each on agreement with humans and on SDP: changing what judges see (\S\ref{sec:critic}), tuning judges on human labels (\S\ref{sec:tune}) and changing how the panel decides (\S\ref{sec:voting}). In Figure~\ref{fig:fixes} the points fall mostly in two corners: a mitigation that raises SDP tends to lower agreement, one that lowers SDP tends to raise it, and the same mitigation can land in either corner depending on the task.

\subsection{Changing what judges see}\label{sec:critic}

We try two changes to what judges see. In \textbf{pairwise comparison} ($\blacktriangle$), judges pick the better of two summaries of the same source, shown in both orders, since relative judgments often agree with humans more than absolute scores \citep{liu2024pairs}. With a \textbf{checklist} ($\blacksquare$), every judge gets the same 4--8 key points per source, extracted once by Qwen3-235B \citep{yang2025qwen3}, a model outside the panel.

Pairwise comparison raises SDP on both SummEval and DialSummEval, by 9--28 points, while agreement with humans stays flat or falls%
. The checklist's results depend on the task: on SummEval relevance it raises SDP by 21.1 points and lowers agreement by 5.3; on DialSummEval it lowers SDP by 10.3 and raises agreement by 8.5, a drop that survives correction for multiple tests only on the full 1--5 Likert scale%
. Shared input lowers the judges' agreement with the raters more than with each other.%

\subsection{Tuning judges on human labels}\label{sec:tune}

Calibration ($\bullet$) changes how we read the judges' scores. Judges score as before, and each judge's pass mark moves from ``4 or above'' to whichever cut best matches the raters on the development items. It raises agreement by 9.1 points on SummEval and 4.7 on DialSummEval but changes SDP by at most 3 points%
\ and not at all on the full Likert scale%
: on SummEval, the new pass marks raise the judges' agreement with each other by 0.07--0.09 and with the raters by 0.02--0.03, and SDP, which compares the two, stays within 1.6 points%
.

A rubric rewrite ($\blacklozenge$) changes what the judges are told to look for. The same independent model, qwen3-235b, reads the judges' disagreements on development items and rewrites the shared rubric over several rounds. We keep a version only if it lowers SDP without lowering judge--human correlation on those items. The rewrite lowers SDP by 8.2--8.8 points on MultiPref with agreement steady%
, but neither drop is detected, and carried unchanged to MT-Bench it does not move SDP%
.

Unlike changing what judges see, tuning on human labels does not add shared divergence: calibration raises agreement with humans and the rubric rewrite holds it, while SDP stays flat or falls.

\subsection{Changing how the panel decides}\label{sec:voting}\label{sec:abstain}\label{sec:silent}

Besides the commonly used majority vote, we try five other voting rules: confidence weighting, the same with centred confidences, counting only order-consistent verdicts, keeping the three most confident judges, and dropping the least confident one. SDP is computed from individual verdicts, so a voting rule leaves it unchanged by construction. Under our model it also caps every rule: no combination of the judges' scores, at any panel size, can correlate with the human signal above $\sqrt{1-\mathrm{SDP}/100}$ (Appendix~\ref{app:derivation}). Nor do the rules help agreement much: $\kappa_{vh}$ moves by at most 0.049, and every change we can detect is a loss (Table~\ref{tab:fixes})%
, so counting votes differently did not offset the shared divergence.

Abstention answers only the items where the judges agree most strongly and sends the rest to humans. It raises agreement ($\kappa_{vh}$ up by 0.06 to 0.19 at 40\% coverage) because the kept items are easier, not because the judges become less alike: SDP on the kept items is no lower than choosing those items alone predicts (Table~\ref{tab:retained}).%

\begin{figure}[t]
\centering
\includegraphics[width=\columnwidth]{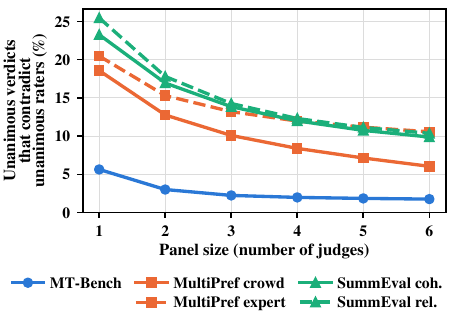}
\caption{How often a unanimous panel contradicts unanimous human raters, by panel size (strict unanimity; mean over all subsets of the six judges). Larger panels are also unanimous on fewer items (Appendix~\ref{app:silent}). Values and paired intervals: Table~\ref{tab:sfr-size}.}
\label{fig:sfr-size}
\end{figure}

A bigger panel is unanimous on fewer items, but right more often. Where all human raters agree, one judge contradicts them 6 to 25\% of the time; six unanimous judges, only 2 to 11\% (Figure~\ref{fig:sfr-size})%
.

\subsection{Lessons for teams running judge panels}\label{sec:practice}

The judge--human gap alone cannot tell noisy raters from a bias the judges share (\S\ref{sec:gap}); SDP can, from multi-rater labels teams often collect, if the raters share no bias (\S\ref{sec:identify}). An audit is one-sided. With three raters on 160--320 SummEval summaries, most random audits detected the divergence%
. Bounding it is harder: almost no audit of up to 400 items showed SDP below 15\%, though all 957 MT-Bench items do (Appendix~\ref{app:audit}). For every panel change, report both human agreement and SDP: calibration raised agreement but not SDP, and pairwise comparison raised SDP but not agreement. %
 SDP also says where to look: pSQM's gap (0.32, $\kappa_{hh}$ 0.08) looks like rater noise, yet SDP is up to 47.8\%, pointing to the judges; FRANK's gap matches SummEval relevance's, yet SDP is 3.0\% against 42.5\%, consistent with rater noise.%

\section{Conclusion}\label{sec:conclusion}
LLM panels can agree strongly while sharing biases that agreement scores alone do not reveal. SDP tells teams whether disagreement with humans goes beyond independent rater noise and is worth investigating. Tracking it alongside human agreement shows whether a change removes shared bias or only raises agreement.

\clearpage
\section*{Limitations}\label{sec:limitations}

\textbf{Attribution.} SDP cannot tell a bias the judges share from one the raters share, so we assume the raters share none (\S\ref{sec:identify}). Our checks favor judge bias but cannot rule out a bias all raters share, and leave SummEval's magnitude uncertain (20--67\%; Appendix~\ref{app:human}). A detected SDP survives a rater bias of up to 15--38\% of the raters' reliable variance on the five substantial cells, but only 3\% on MT-Bench and 0.3\% on FRANK (Figure~\ref{fig:gamma}). SDP measures divergence from human preference, not error: the judges may share a signal the raters miss \citep{tan2025judgebench}. We do not stratify by rater agreement, which would bias $\rho_{hh}$.%

\textbf{Model and metric.} The variance-share reading is exact only for tetrachoric correlations under a probit model with exchangeable judges; $\kappa$ has no derivation. Outside the model the estimate moves by a few points (Appendix~\ref{app:stress}): family-shared errors add 1--7 (at most 1.6 on our panels), non-normal latents 1--6, and rater subgroups subtract up to 12, so we do not interpret small differences. Spearman's correction is unstable at low reliability \citep{zimmerman2007}, most on pSQM and MultiPref.%

\textbf{Ties and cuts.} Neither tie mode is clean: dropping order flips attenuates the standard estimator, and keeping them charges judges for an order sensitivity the raters were never tested for (Appendix~\ref{app:validation}). Pointwise SDP depends on the cut where latents are not normal: SummEval holds from $\geq$3 to $\geq$5, but DialSummEval ranges 0--62\% and pSQM 12--48\% (Table~\ref{tab:cuts}). Dichotomized magnitudes are not comparable with pairwise ones.%

\textbf{Power.} At a true SDP of 20\%, the calibrated designs detect it in 99.6--100\% of replicates; at 10\%, MultiPref only in 57\% (Appendix~\ref{sec:power}). FRANK's 3.0\% is at the margin: a FRANK-calibrated design detects its own estimate in 47\% of replicates. DialSummEval, pSQM and REALSumm have no calibrated simulation.%

\textbf{Panel changes.} Voting rules cannot move SDP by construction. Each other change was tested against one control, with uneven power: for most checklist rows and the MultiPref rubric rewrite, reductions under 13--21 points were undetectable, so the rewrite's 8--9 point drop is inconclusive (Table~\ref{tab:fixes}). Under Holm correction the pairwise and SummEval-relevance checklist increases survive; the one reduction (DialSummEval checklist) survives only on the full Likert scale. Changes in SDP predicted the direction of agreement change with independent raters in 3 of 9 cases, against 4 for agreement and 6 for judge consistency (Appendix~\ref{app:audit}); SDP measures shared divergence, not future agreement.%

\textbf{Abstention and silent failures.} The kept-item calibration assumes the Gaussian model with clean raters, and the abstention curves are unpaired. The silent-failure counts are exploratory and count opposition to agreeing raters, not proven errors; the panel-size curves cover only subsets of our six judges.

\textbf{Scope.} Seven public benchmarks, four of them scoring pre-LLM system outputs, so SDP may differ on current outputs. FRANK, REALSumm and DialSummEval release no rater IDs (we treat list or release position as the rater), and FRANK and REALSumm get only the voting and abstention tests; their human tasks also differ from the judges'. Six judges from four families run through one API, with one prompt per format, at temperature 0 and without reasoning on pairwise prompts. A paraphrase moves SDP by a few points, but prompt sensitivity was not tested systematically. Several of the closest related works are 2026 preprints.%

\section*{Ethics Statement}

We use only existing public datasets under their released terms: MT-Bench human judgments (CC-BY-4.0), MultiPref (ODC-BY), SummEval (annotations MIT; CNN/DailyMail articles), DialSummEval (MIT; SAMSum dialogues, CC BY-NC-ND 4.0) WMT20 pSQM (Apache-2.0; WMT newstest2020 sources), FRANK (MIT; CNN/DailyMail and XSum articles) and REALSumm (CC-BY-4.0; CNN/DailyMail articles). We collected no new human annotations. The judges are commercial and open-weight models accessed through one cloud API. SDP is a diagnostic. A low or undetected SDP does not show that a panel agrees with humans, and SDP assumes the human raters share no bias of their own (\S\ref{sec:model} and Limitations). It should not be used to justify replacing human evaluation.

\section*{Use of AI Writing Assistance}

The research, including its design, experiments, analysis and writing, is the authors' own work. We used Claude (Anthropic) as a proofreader and sounding board. It pointed out unclear phrasing, proposed structural edits and helped scaffold parts of the experimental code; we reviewed and revised all of this ourselves. No AI system produced research claims or final prose.

\bibliography{custom}

@article{calderon2025alt,
  author  = {Calderon, Nitay and Reichart, Roi and Dror, Rotem},
  title   = {The Alternative Annotator Test for {LLM}-as-a-Judge: How to Statistically Justify Replacing Human Annotators with {LLMs}},
  journal = {arXiv preprint arXiv:2501.10970},
  year    = {2025}
}

@inproceedings{mukherjee2026geometry,
  title     = {The Geometry of {LLM}-as-Judge: Why Inter-{LLM} Consensus Is Not Human Alignment},
  author    = {Mukherjee, Sourabrata and Abid, Hamna and Bali, Kalika and Sitaram, Sunayana},
  editor    = {Lee, Hung-Yi and Dev, Sunipa and Li, Jessy and Elliott, Desmond},
  booktitle = {Findings of the {A}ssociation for {C}omputational {L}inguistics: {EMNLP} 2026},
  month     = oct,
  year      = {2026},
  address   = {Budapest, Hungary},
  publisher = {Association for Computational Linguistics},
  url       = {https://aclanthology.org/2026.findings-emnlp.1696/},
  doi       = {10.18653/2026.findings-emnlp.1696},
  pages     = {36237--36266},
  isbn      = {979-8-89176-462-0}
}

@article{goel2025great,
  author  = {Goel, Shashwat and Struber, Joschka and Auzina, Ilze Amanda and Chandra, Karuna K. and Kumaraguru, Ponnurangam and Kiela, Douwe and Prabhu, Ameya and Bethge, Matthias and Geiping, Jonas},
  title   = {Great Models Think Alike and this Undermines {AI} Oversight},
  journal = {arXiv preprint arXiv:2502.04313},
  year    = {2025}
}

@inproceedings{kim2025correlated,
  author    = {Kim, Elliot and Garg, Avi and Peng, Kenny and Garg, Nikhil},
  title     = {Correlated Errors in Large Language Models},
  booktitle = {International Conference on Machine Learning (ICML)},
  year      = {2025},
  note      = {arXiv:2506.07962}
}

@article{kohli2026nine,
  author  = {Kohli, Guneet},
  title   = {Nine Judges, Two Effective Votes: Correlated Errors Undermine {LLM} Evaluation Panels},
  journal = {arXiv preprint arXiv:2605.29800},
  year    = {2026}
}

@inproceedings{elangovan2025,
  author    = {Elangovan, Aparna and Xu, Lei and Ko, Jongwoo and Elyasi, Mahsa and Liu, Ling and Bodapati, Sravan and Roth, Dan},
  title     = {Beyond Correlation: The Impact of Human Uncertainty in Measuring the Effectiveness of Automatic Evaluation and {LLM}-as-a-Judge},
  booktitle = {International Conference on Learning Representations (ICLR)},
  year      = {2025},
  note      = {arXiv:2410.03775}
}

@article{sunkavalli2026,
  author  = {Sunkavalli, Veerendra Kumar},
  title   = {A Closed-Form Estimator and Diagnostic Battery for Anchor-Judge Error Correlation, Under a Single-Common-Factor Model},
  journal = {arXiv preprint arXiv:2609.08826},
  year    = {2026}
}

@article{verga2024poll,
  author  = {Verga, Pat and Hofstatter, Sebastian and Althammer, Sophia and Su, Yixuan and Piktus, Aleksandra and Arkhangorodsky, Arkady and Xu, Minjie and White, Naomi and Lewis, Patrick},
  title   = {Replacing Judges with Juries: Evaluating {LLM} Generations with a Panel of Diverse Models},
  journal = {arXiv preprint arXiv:2404.18796},
  year    = {2024}
}

@article{arxiv240608598,
  author  = {Zhao, Justin and Plaza-del-Arco, Flor Miriam and Genchel, Benjamin and Curry, Amanda Cercas},
  title   = {Language Model Council: Democratically Benchmarking Foundation Models on Highly Subjective Tasks},
  journal = {arXiv preprint arXiv:2406.08598},
  year    = {2024}
}

@inproceedings{arxiv241116594,
  title     = {From Generation to Judgment: Opportunities and Challenges of {LLM}-as-a-judge},
  author    = {Li, Dawei and Jiang, Bohan and Huang, Liangjie and Beigi, Alimohammad and Zhao, Chengshuai and Tan, Zhen and Bhattacharjee, Amrita and Jiang, Yuxuan and Chen, Canyu and Wu, Tianhao and Shu, Kai and Cheng, Lu and Liu, Huan},
  editor    = {Christodoulopoulos, Christos and Chakraborty, Tanmoy and Rose, Carolyn and Peng, Violet},
  booktitle = {Proceedings of the 2025 Conference on Empirical Methods in Natural Language Processing},
  month     = nov,
  year      = {2025},
  address   = {Suzhou, China},
  publisher = {Association for Computational Linguistics},
  url       = {https://aclanthology.org/2025.emnlp-main.138/},
  doi       = {10.18653/v1/2025.emnlp-main.138},
  pages     = {2757--2791},
  isbn      = {979-8-89176-332-6}
}

@article{arxiv260603650,
  author  = {Apartsin, Alexander and Aperstein, Yehudit},
  title   = {{CoEval}: Ranking Language Models for Custom Tasks Without Labeled Data or Trustworthy Benchmarks},
  journal = {arXiv preprint arXiv:2606.03650},
  year    = {2026}
}

@inproceedings{plank2022problem,
  author    = {Plank, Barbara},
  title     = {The ``Problem'' of Human Label Variation: On Ground Truth in Data, Modeling and Evaluation},
  booktitle = {Proceedings of the 2022 Conference on Empirical Methods in Natural Language Processing (EMNLP)},
  year      = {2022},
  note      = {arXiv:2211.02570}
}

@inproceedings{wang2024large,
  author    = {Wang, Peiyi and Li, Lei and Chen, Liang and Cai, Zefan and Zhu, Dawei and Lin, Binghuai and Cao, Yunbo and Liu, Qi and Liu, Tianyu and Sui, Zhifang},
  title     = {Large Language Models are not Fair Evaluators},
  booktitle = {Proceedings of the 62nd Annual Meeting of the Association for Computational Linguistics (ACL)},
  year      = {2024},
  note      = {arXiv:2305.17926}
}

@inproceedings{jung2025trust,
  author    = {Jung, Jaehun and Brahman, Faeze and Choi, Yejin},
  title     = {Trust or Escalate: {LLM} Judges with Provable Guarantees for Human Agreement},
  booktitle = {International Conference on Learning Representations (ICLR)},
  year      = {2025},
  note      = {arXiv:2407.18370}
}

@article{han2026agreement,
  author  = {Han, Sangdo and Kim, Moonsoo},
  title   = {Agreement Without Alignment: Label-Free Rubric Clarification Increases {LLM}-Judge Consensus but Not Agreement with Humans},
  journal = {arXiv preprint arXiv:2610.13303},
  year    = {2026}
}

@article{norman2026reliability,
  author  = {Norman, Justin D. and Rivera, Michael U. and Hughes, D. Alex},
  title   = {Reliability without Validity: A Systematic, Large-Scale Evaluation of {LLM}-as-a-Judge Models Across Agreement, Consistency, and Bias},
  journal = {arXiv preprint arXiv:2606.19544},
  year    = {2026}
}

@article{balasubramanian2026dependence,
  author  = {Balasubramanian, Krishnakumar and Podkopaev, Aleksandr and Kasiviswanathan, Shiva Prasad},
  title   = {Dependence-Aware Label Aggregation for {LLM}-as-a-Judge via {Ising} Models},
  journal = {arXiv preprint arXiv:2601.22336},
  year    = {2026}
}

@inproceedings{zheng2023judging,
  author    = {Zheng, Lianmin and Chiang, Wei-Lin and Sheng, Ying and Zhuang, Siyuan and Wu, Zhanghao and Zhuang, Yonghao and Lin, Zi and Li, Zhuohan and Li, Dacheng and Xing, Eric P. and Zhang, Hao and Gonzalez, Joseph E. and Stoica, Ion},
  title     = {Judging {LLM}-as-a-Judge with {MT}-Bench and Chatbot Arena},
  booktitle = {NeurIPS 2023 Datasets and Benchmarks Track},
  year      = {2023},
  note      = {arXiv:2306.05685}
}

@article{miranda2024hybrid,
  author  = {Miranda, Lester James V. and Wang, Yizhong and Elazar, Yanai and Kumar, Sachin and Pyatkin, Valentina and Brahman, Faeze and Smith, Noah A. and Hajishirzi, Hannaneh and Dasigi, Pradeep},
  title   = {Hybrid Preferences: Learning to Route Instances for Human vs. {AI} Feedback},
  journal = {arXiv preprint arXiv:2410.19133},
  year    = {2024}
}

@article{fabbri-etal-2021-summeval,
  title     = {{S}umm{E}val: Re-evaluating Summarization Evaluation},
  author    = {Fabbri, Alexander R. and Kry{\'s}ci{\'n}ski, Wojciech and McCann, Bryan and Xiong, Caiming and Socher, Richard and Radev, Dragomir},
  journal   = {Transactions of the Association for Computational Linguistics},
  volume    = {9},
  year      = {2021},
  publisher = {MIT Press},
  doi       = {10.1162/tacl_a_00373},
  pages     = {391--409}
}

@article{spearman1904,
  author  = {Spearman, C.},
  title   = {The Proof and Measurement of Association between Two Things},
  journal = {The American Journal of Psychology},
  volume  = {15},
  number  = {1},
  year    = {1904},
  doi     = {10.2307/1412159}
}

@article{pearson1900,
  author  = {Pearson, Karl},
  title   = {Mathematical Contributions to the Theory of Evolution. {VII}. On the Correlation of Characters not Quantitatively Measurable},
  journal = {Philosophical Transactions of the Royal Society of London. Series A},
  volume  = {195},
  pages   = {1--47},
  year    = {1900},
  doi     = {10.1098/rsta.1900.0022}
}

@article{cohen1960,
  author  = {Cohen, Jacob},
  title   = {A Coefficient of Agreement for Nominal Scales},
  journal = {Educational and Psychological Measurement},
  volume  = {20},
  number  = {1},
  pages   = {37--46},
  year    = {1960},
  doi     = {10.1177/001316446002000104}
}

@article{campbell1959,
  author  = {Campbell, Donald T. and Fiske, Donald W.},
  title   = {Convergent and Discriminant Validation by the Multitrait-Multimethod Matrix},
  journal = {Psychological Bulletin},
  volume  = {56},
  number  = {2},
  pages   = {81--105},
  year    = {1959},
  doi     = {10.1037/h0046016}
}

@article{geifman2017selective,
  author  = {Geifman, Yonatan and El-Yaniv, Ran},
  title   = {Selective Classification for Deep Neural Networks},
  journal = {arXiv preprint arXiv:1705.08500},
  year    = {2017}
}

@article{hossain2026agreement,
  author  = {Elias Hossain and Niloofar Yousefi and Ser-Nam Lim},
  title   = {Agreement Overstates Evidence: Error Dependence in {LLM} Judge Consensus},
  journal = {arXiv preprint arXiv:2609.22512},
  year    = {2026}
}

@article{ye2024justice,
  author  = {Jiayi Ye and Yanbo Wang and Yue Huang and Dongping Chen and Qihui Zhang and Nuno Moniz and Tian Gao and Werner Geyer and Chao Huang and Pin-Yu Chen and Nitesh V Chawla and Xiangliang Zhang},
  title   = {Justice or Prejudice? Quantifying Biases in {LLM}-as-a-Judge},
  journal = {arXiv preprint arXiv:2410.02736},
  year    = {2024}
}

@inproceedings{koo-etal-2024-benchmarking,
    title = "Benchmarking Cognitive Biases in Large Language Models as Evaluators",
    author = "Koo, Ryan  and
      Lee, Minhwa  and
      Raheja, Vipul  and
      Park, Jong Inn  and
      Kim, Zae Myung  and
      Kang, Dongyeop",
    editor = "Ku, Lun-Wei  and
      Martins, Andre  and
      Srikumar, Vivek",
    booktitle = "Findings of the {A}ssociation for {C}omputational {L}inguistics: {ACL} 2024",
    month = aug,
    year = "2024",
    address = "Bangkok, Thailand",
    publisher = "Association for Computational Linguistics",
    url = "https://aclanthology.org/2024.findings-acl.29/",
    doi = "10.18653/v1/2024.findings-acl.29",
    pages = "517--545"
}

@inproceedings{thakur2024judging,
    title = "Judging the Judges: Evaluating Alignment and Vulnerabilities in {LLM}s-as-Judges",
    author = "Thakur, Aman Singh  and
      Choudhary, Kartik  and
      Ramayapally, Venkat Srinik  and
      Vaidyanathan, Sankaran  and
      Hupkes, Dieuwke",
    editor = "Arviv, Ofir  and
      Clinciu, Miruna  and
      Dhole, Kaustubh  and
      Dror, Rotem  and
      Gehrmann, Sebastian  and
      Habba, Eliya  and
      Itzhak, Itay  and
      Mille, Simon  and
      Perlitz, Yotam  and
      Santus, Enrico  and
      Sedoc, Jo{\~a}o  and
      Shmueli Scheuer, Michal  and
      Stanovsky, Gabriel  and
      Tafjord, Oyvind",
    booktitle = "Proceedings of the Fourth Workshop on Generation, Evaluation and Metrics ({GEM}{\texttwosuperior})",
    month = jul,
    year = "2025",
    address = "Vienna, Austria and virtual meeting",
    publisher = "Association for Computational Linguistics",
    url = "https://aclanthology.org/2025.gem-1.33/",
    pages = "404--430",
    ISBN = "979-8-89176-261-9"
}

@article{zhao2026care,
  author  = {Jitian Zhao and Changho Shin and Tzu-Heng Huang and Satya Sai Srinath Namburi GNVV and Frederic Sala},
  title   = {{CARE}: Confounder-Aware Aggregation for Reliable {LLM} Evaluation},
  journal = {arXiv preprint arXiv:2603.00039},
  year    = {2026}
}

@misc{anthropic2025sonnet45,
  author       = {{Anthropic}},
  title        = {System Card: {Claude Sonnet 4.5}},
  year         = {2025},
  howpublished = {\url{https://www.anthropic.com/claude-sonnet-4-5-system-card}}
}

@misc{anthropic2025haiku45,
  author       = {{Anthropic}},
  title        = {System Card: {Claude Haiku 4.5}},
  year         = {2025},
  howpublished = {\url{https://www.anthropic.com/claude-haiku-4-5-system-card}}
}

@misc{openai2025gptoss,
  author = {{OpenAI}},
  title  = {gpt-oss-120b \& gpt-oss-20b Model Card},
  year   = {2025},
  note   = {arXiv:2508.10925}
}

@misc{mistral2024large2,
  author       = {{Mistral AI}},
  title        = {Large Enough: {Mistral Large 2}},
  year         = {2024},
  howpublished = {\url{https://mistral.ai/news/mistral-large-2407}}
}

@misc{amazon2024nova,
  title         = {The {Amazon Nova} Family of Models: Technical Report and Model Card},
  author        = {{Amazon AGI} and Langford, Aaron and Shah, Aayush and Gupta, Abhanshu and others},
  year          = {2025},
  eprint        = {2506.12103},
  archivePrefix = {arXiv},
  primaryClass  = {cs.AI},
  url           = {https://arxiv.org/abs/2506.12103}
}

@article{freitag2021experts,
  title     = {Experts, Errors, and Context: A Large-Scale Study of Human Evaluation for Machine Translation},
  author    = {Freitag, Markus and Foster, George and Grangier, David and Ratnakar, Viresh and Tan, Qijun and Macherey, Wolfgang},
  journal   = {Transactions of the Association for Computational Linguistics},
  volume    = {9},
  year      = {2021},
  address   = {Cambridge, MA},
  publisher = {MIT Press},
  url       = {https://aclanthology.org/2021.tacl-1.87/},
  doi       = {10.1162/tacl_a_00437},
  pages     = {1460--1474}
}

@inproceedings{pagnoni-etal-2021-understanding,
  title     = {Understanding Factuality in Abstractive Summarization with {FRANK}: A Benchmark for Factuality Metrics},
  author    = {Pagnoni, Artidoro and Balachandran, Vidhisha and Tsvetkov, Yulia},
  booktitle = {Proceedings of the 2021 Conference of the {N}orth {A}merican Chapter of the {A}ssociation for {C}omputational {L}inguistics: Human Language Technologies},
  month     = jun,
  year      = {2021},
  address   = {Online},
  publisher = {Association for Computational Linguistics},
  url       = {https://aclanthology.org/2021.naacl-main.383/},
  doi       = {10.18653/v1/2021.naacl-main.383},
  pages     = {4812--4829}
}

@inproceedings{bhandari-etal-2020-evaluating,
  title     = {Re-evaluating Evaluation in Text Summarization},
  author    = {Bhandari, Manik and Gour, Pranav Narayan and Ashfaq, Atabak and Liu, Pengfei and Neubig, Graham},
  booktitle = {Proceedings of the 2020 Conference on Empirical Methods in Natural Language Processing ({EMNLP})},
  month     = nov,
  year      = {2020},
  address   = {Online},
  publisher = {Association for Computational Linguistics},
  url       = {https://aclanthology.org/2020.emnlp-main.751/},
  doi       = {10.18653/v1/2020.emnlp-main.751},
  pages     = {9347--9359}
}

@article{lindell2001accounting,
  author  = {Lindell, Michael K. and Whitney, David J.},
  title   = {Accounting for Common Method Variance in Cross-Sectional Research Designs},
  journal = {Journal of Applied Psychology},
  volume  = {86},
  number  = {1},
  pages   = {114--121},
  year    = {2001}
}

@inproceedings{dubois2024length,
  author    = {Dubois, Yann and Galambosi, Bal{\'a}zs and Liang, Percy and Hashimoto, Tatsunori B.},
  title     = {Length-Controlled {AlpacaEval}: A Simple Way to Debias Automatic Evaluators},
  booktitle = {Conference on Language Modeling (COLM)},
  year      = {2024},
  note      = {arXiv:2404.04475}
}

@inproceedings{liu2024pairs,
  author    = {Liu, Yinhong and Zhou, Han and Guo, Zhijiang and Shareghi, Ehsan and Vuli{\'c}, Ivan and Korhonen, Anna and Collier, Nigel},
  title     = {Aligning with Human Judgement: The Role of Pairwise Preference in Large Language Model Evaluators},
  booktitle = {Conference on Language Modeling (COLM)},
  year      = {2024},
  note      = {arXiv:2403.16950}
}

@article{cai2026dial,
  author  = {Cai, Zesheng and Fan, Yingqi and Chen, Sichang and Du, Jin-Hong},
  title   = {{DIAL}: Position-Debiased {LLM} Judges with Adaptive Human Preference Calibration},
  journal = {arXiv preprint arXiv:2609.31215},
  year    = {2026}
}

@article{tiwari2026consistency,
  author  = {Tiwari, Aakash Kumar},
  title   = {When Consistency Does Not Mean Reliability: Evaluating Local {LLM} Judges Against Human Ratings},
  journal = {arXiv preprint arXiv:2609.13824},
  year    = {2026}
}

@inproceedings{liu2024calibrating,
  author    = {Liu, Yuxuan and Yang, Tianchi and Huang, Shaohan and Zhang, Zihan and Huang, Haizhen and Wei, Furu and Deng, Weiwei and Sun, Feng and Zhang, Qi},
  title     = {Calibrating {LLM}-Based Evaluator},
  booktitle = {Proceedings of the 2024 Joint International Conference on Computational Linguistics, Language Resources and Evaluation ({LREC}-{COLING} 2024)},
  pages     = {2638--2656},
  year      = {2024},
  url       = {https://aclanthology.org/2024.lrec-main.237/}
}

@inproceedings{gao2022dialsummeval,
  author    = {Gao, Mingqi and Wan, Xiaojun},
  title     = {{DialSummEval}: Revisiting Summarization Evaluation for Dialogues},
  booktitle = {Proceedings of the 2022 Conference of the North American Chapter of the Association for Computational Linguistics: Human Language Technologies},
  pages     = {5693--5709},
  year      = {2022},
  doi       = {10.18653/v1/2022.naacl-main.418}
}

@article{olsson1979,
  author  = {Olsson, Ulf},
  title   = {Maximum Likelihood Estimation of the Polychoric Correlation Coefficient},
  journal = {Psychometrika},
  volume  = {44},
  number  = {4},
  pages   = {443--460},
  year    = {1979},
  doi     = {10.1007/BF02296207}
}

@misc{yang2025qwen3,
  author = {An Yang and others},
  title  = {{Qwen3} Technical Report},
  year   = {2025},
  note   = {arXiv:2505.09388}
}

@inproceedings{bavaresco2025llms,
  title     = {{LLM}s instead of Human Judges? A Large Scale Empirical Study across 20 {NLP} Evaluation Tasks},
  author    = {Bavaresco, Anna and Bernardi, Raffaella and Bertolazzi, Leonardo and Elliott, Desmond and Fern{\'a}ndez, Raquel and Gatt, Albert and Ghaleb, Esam and Giulianelli, Mario and Hanna, Michael and Koller, Alexander and Martins, Andre and Mondorf, Philipp and Neplenbroek, Vera and Pezzelle, Sandro and Plank, Barbara and Schlangen, David and Suglia, Alessandro and Surikuchi, Aditya K and Takmaz, Ece and Testoni, Alberto},
  editor    = {Che, Wanxiang and Nabende, Joyce and Shutova, Ekaterina and Pilehvar, Mohammad Taher},
  booktitle = {Proceedings of the 63rd Annual Meeting of the {A}ssociation for {C}omputational {L}inguistics (Volume 2: Short Papers)},
  month     = jul,
  year      = {2025},
  address   = {Vienna, Austria},
  publisher = {Association for Computational Linguistics},
  url       = {https://aclanthology.org/2025.acl-short.20/},
  doi       = {10.18653/v1/2025.acl-short.20},
  pages     = {238--255}
}

@inproceedings{tan2025judgebench,
  author    = {Tan, Sijun and Zhuang, Siyuan and Montgomery, Kyle and Tang, William Y. and Cuadron, Alejandro and Wang, Chenguang and Popa, Raluca Ada and Stoica, Ion},
  title     = {{JudgeBench}: A Benchmark for Evaluating {LLM}-based Judges},
  booktitle = {The Thirteenth International Conference on Learning Representations (ICLR)},
  year      = {2025},
  note      = {arXiv:2410.12784}
}

@inproceedings{wong2021cross,
  title     = {Cross-replication Reliability -- An Empirical Approach to Interpreting Inter-rater Reliability},
  author    = {Wong, Ka and Paritosh, Praveen and Aroyo, Lora},
  booktitle = {Proceedings of the 59th Annual Meeting of the Association for Computational Linguistics and the 11th International Joint Conference on Natural Language Processing (Volume 1: Long Papers)},
  month     = aug,
  year      = {2021},
  address   = {Online},
  publisher = {Association for Computational Linguistics},
  pages     = {7053--7065},
  url       = {https://aclanthology.org/2021.acl-long.548/},
  doi       = {10.18653/v1/2021.acl-long.548}
}

@article{zimmerman2007,
  author  = {Zimmerman, Donald W.},
  title   = {Correction for Attenuation with Biased Reliability Estimates and Correlated Errors in Populations and Samples},
  journal = {Educational and Psychological Measurement},
  volume  = {67},
  number  = {6},
  pages   = {920--939},
  year    = {2007}
}

\appendix

\section{Measuring SDP}\label{app:measuring}

\subsection{Latent correlations}\label{app:measuring-latent}

\textbf{Model and likelihood.} Under Eq.~\eqref{eq:threshold}, the $2\times2$ table of two raters $r$ and $s$ has cell probabilities $\pi_{11} = P(u_r > \tau_r, u_s > \tau_s; \rho)$, $\pi_{10} = 1-\Phi(\tau_r) - \pi_{11}$, $\pi_{01} = 1-\Phi(\tau_s) - \pi_{11}$ and $\pi_{00} = 1-\pi_{11}-\pi_{10}-\pi_{01}$, and the log-likelihood of the observed counts is $\ell = \sum_{ab} n_{ab}\log\pi_{ab}$. With $K$ ordered categories each rater has thresholds $-\infty = \tau_{r,0} < \tau_{r,1} < \dots < \tau_{r,K} = \infty$, and $\pi_{kl} = P(\tau_{r,k-1} < u_r \le \tau_{r,k},\ \tau_{s,l-1} < u_s \le \tau_{s,l}; \rho)$ enters the same sum. These are the tetrachoric \citep{pearson1900} and polychoric \citep{olsson1979} correlations.

\textbf{Fitting.} Every estimator fits in two steps. The thresholds come from the cumulative marginal shares, $\hat\tau_{r,k} = \Phi^{-1}(\text{share of } r\text{'s labels in categories} \le k)$, which in the binary case is $\hat\tau_r = \Phi^{-1}(1-p_r)$; then $\hat\rho$ maximizes $\ell$ with the thresholds fixed. In the binary case $\hat\rho$ solves $\pi_{11}(\rho) = n_{11}/n$, which we find by Brent's method on $[-0.999, 0.999]$, evaluating the orthant probability by 64-node Gauss--Legendre quadrature%
. A $2\times2$ table has three free cells and the model three parameters, so whenever all four cells are nonzero the two-step fit is also the joint maximum-likelihood fit of that table. The polychoric fit minimizes $-\ell$ by bounded one-dimensional search%
. All fitting uses SciPy.

\textbf{Undefined estimates.} A tetrachoric is undefined, never clamped, below 20 items, at a pass rate of 0 or 1, with an empty both-pass cell or one empty off-diagonal cell, or with no root in $[-0.999, 0.999]$%
; ordinal fits are undefined below 20 items or with fewer than two occupied categories%
. An empty both-fail cell is treated the same way. It occurs in no table behind a reported value except one pSQM bootstrap table, and treating it as undefined moves pSQM's lower end from 30.9 to 31.0%
.

\subsection{Derivation, identification and bound}\label{app:derivation}\label{app:identify}

Each item \emph{i} (a pair of responses, or one summary) has a latent quality signal $d_i \sim N(0,1)$ and an independent shared feature $z_i \sim N(0,1)$. Judge \emph{j} and human rater \emph{r} form utilities
\begin{equation*}
u_{ij} = a\,d_i + w\,z_i + e_{ij}, \qquad u_{ir} = b\,d_i + e_{ir},
\end{equation*}
with independent noise $e_{ij}, e_{ir} \sim N(0,1)$, and report a binary label by thresholding them, with thresholds that may differ by rater. All judges see the same $z_i$; no human does. In the latent (tetrachoric; \citealp{pearson1900}) metric,
\begin{align*}
\rho_{jj} &= \frac{a^2+w^2}{a^2+w^2+1}, \qquad \rho_{hh} = \frac{b^2}{b^2+1},\\
\rho_{jh} &= \frac{ab}{\sqrt{(a^2+w^2+1)(b^2+1)}},
\end{align*}
so the disattenuated judge--human correlation of Eq.~\eqref{eq:fraction} is
\begin{equation*}
\rho^* = \frac{\rho_{jh}}{\sqrt{\rho_{jj}\,\rho_{hh}}} = \frac{a}{\sqrt{a^2+w^2}} = \frac{1}{\sqrt{1+\beta^2}},
\end{equation*}
with $\beta = w/a$. The human loading $b$ cancels. Solving for $\beta$ gives $\hat\beta = \sqrt{\rho_{jj}\rho_{hh}/\rho_{jh}^{2} - 1}$, and Eq.~\eqref{eq:fraction} becomes
\begin{equation*}
\mathrm{SDP} = 100\,(1-\rho^{*2}) = 100\,\frac{\hat\beta^2}{1+\hat\beta^2}.
\end{equation*}
In the model SDP equals $100\,w^2/(a^2+w^2)$: the \textbf{Shared Judge Divergence Percentage} is the percentage of the judges' reliable common variance, $a^2+w^2$, that comes from the shared feature rather than from the signal the humans read. It is zero when $w = 0$ for any $a$ and $b$, and it does not move when humans become noisier. The raw gap $\rho_{jj} - \rho_{jh}$ has neither property: it is positive whenever the judges are the more reliable raters.

\textbf{Attribution.} If the humans share a feature of their own, $u_{ir} = b\,d_i + v\,y_i + e_{ir}$, then even with $w = 0$ we get $\rho^* = b/\sqrt{b^2+v^2} < 1$, the signature of shared divergence among the judges. Reading SDP as judge divergence therefore assumes clean human raters (\S\ref{sec:identify} and Limitations).

\textbf{A ceiling for any aggregate.} For any function $f$ of a panel's $k$ utilities, $\mathrm{corr}(f,d)^2 \le \mathrm{Var}(E[d\mid u_{i1},\dots,u_{ik}])$. Under the model $E[d\mid u]$ is linear in the panel mean, with variance $ka^2/(k(a^2+w^2)+1) < a^2/(a^2+w^2) = 1-S$. Any aggregate of the panel's verdicts, including majority and weighted votes at any panel size, is therefore capped at $\sqrt{1-S}$. The mean of the panel's utilities approaches the cap as $k\to\infty$; votes over thresholded verdicts discard information and need not reach it. The cap applies to the latent human signal, and agreement with any one rater is lower still.

\textbf{How far SDP moves when the assumption fails.} Write $S=\mathrm{SDP}/100$ for the value the three latent correlations give, and let $\gamma$ bound the share of the humans' reliable common variance that does not come from the signal $d$, whatever its direction. With homogeneous judges and humans and $\rho_{jh}>0$, the judges' true divergence from $d$, as a share, lies in
\begin{equation}
\begin{split}
\Big[&\big(\sqrt{S(1-\gamma)}-\sqrt{\gamma(1-S)}\big)^2,\\
&\big(\sqrt{S(1-\gamma)}+\sqrt{\gamma(1-S)}\big)^2\Big],
\end{split}
\label{eq:bound}
\end{equation}
with the lower end 0 once $\gamma \geq S$ and the upper end 1 once $\gamma \geq 1-S$. The interval is sharp: every value in it is produced by some contamination within the bound.%
\ Its width grows with $\sqrt{\gamma}$, and it ignores sampling error.

\textbf{A check on SummEval.} Because the same three experts score every summary, we can test a one-factor model in which they load on $d$ alone. It is rejected (RMSE 0.046 and 0.041 on coherence and relevance $\geq$4, against null 95th percentiles of 0.019 and 0.023)%
. A factor the experts share could explain the misfit, so SDP's magnitude on SummEval is uncertain (Appendix~\ref{app:human})%
.

\textbf{Unequal loadings and $\kappa$.} The identity is exact for tetrachoric correlations when all judges share loadings, and all raters do. On SummEval's design, unequal rater loadings shift it little (19.1\% and 19.6\% for a planted 20\%)%
. Unequal judge loadings change what SDP measures, not whether it detects. For any loadings, $1-S=(1-S_m)/(1-\delta)$, where $S_m$ is the SDP of the panel's average (centroid) judge and $\delta\ge0$ grows with the spread of loadings, so $S\le S_m$. SDP is then no longer any single judge's variance share: on SummEval's design, judge loadings with a CV of 0.5 make a planted 17\% share read 23--24\%, while at zero shared divergence SDP stays at zero%
. Cohen's $\kappa$ \citep{cohen1960} is not a correlation, so $\kappa$ rows have no derivation.

\subsection{Estimators}\label{app:estimators}

Reported SDP uses the single-order estimator on pairwise data and the rater-aware one on scored data with rater identities; on FRANK and REALSumm, which have none, it uses exchangeable rater draws. The standard estimator filters order flips and pools raters.

\textbf{Standard plug-in.} Order flips count as ties and scores are cut. Two raters are drawn per item, the first paired with every judge, and tables with fewer than 60 non-tie items are dropped%
. SDP (Eq.~\eqref{eq:fraction}, truncated at 0) averages 25 rater draws%
, with a 1,000-replicate bootstrap%
\ over items, or articles on SummEval%
. We never use a consensus label, which would bias SDP toward zero.

\textbf{Two biases in real designs.} Both lower SDP. Dropping order-flipped verdicts keeps the items judges find easy, which inflates $\hat\rho_{jh}$ relative to $\sqrt{\hat\rho_{jj}\hat\rho_{hh}}$; pooling SummEval's experts, whose thresholds differ, lowers $\hat\rho_{hh}$%
. Dropping human ties adds a smaller effect of either sign%
.

\textbf{Single-order estimator (pairwise).} Each judge's verdict on an item comes from one randomly chosen order, so a position effect becomes noise independent across judges, which the correction absorbs%
. SDP averages 200 order assignments with 25 rater draws each, truncated at 0 once after averaging. Each bootstrap replicate resamples items, then averages 25 fresh pairs of order assignment and rater draw, so draw noise enters the interval once rather than twice (Appendix~\ref{sec:power})%
.

\textbf{Rater-aware estimator (pointwise).} SummEval's three experts score every summary, so $\hat\rho_{jh}$ averages the 18 judge--expert tables and $\hat\rho_{hh}$ the 3 expert pairs; each tetrachoric respects one expert's threshold%
. The interval uses 1,000 article resamples%
. Ordinal SDP (Appendix~\ref{app:ordinal}) replaces each tetrachoric with a polychoric correlation on the full scale.

\textbf{Exchangeable estimator (FRANK, REALSumm).} Neither dataset identifies its raters, so two distinct raters are drawn uniformly per item, the first paired with every judge. SDP averages 25 draws, truncated at 0 once, with 1,000 bootstrap replicates over articles or documents, each averaging 25 fresh draws%
. With no ties to filter, it is close to the standard plug-in (FRANK 3.0\% here against 4.6\% in Table~\ref{tab:robustness}, from a separate run). It pools raters, so it reads low when their thresholds differ. As a sensitivity check, the rater-aware estimator treats each rater's list position as a slot.

\section{Validation in simulation}\label{app:validation}

\begin{figure*}[t]
\centering
\includegraphics[width=0.78\textwidth]{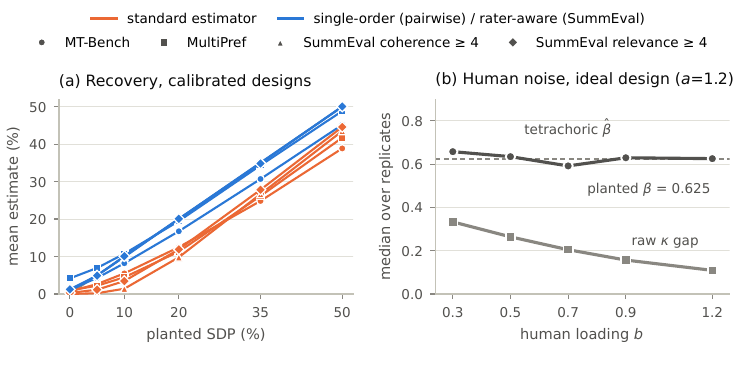}
\caption{Simulation. \textbf{(a)} Mean SDP estimate over 1,000 replicates against planted SDP, in designs calibrated to each benchmark, for the standard and the corrected estimator. \textbf{(b)} Ideal design (960 items, 5 judges, 2 raters per item, $a=1.2$): median tetrachoric $\hat\beta$ and raw $\kappa$ gap as the human loading $b$ varies; dashed line: planted $\beta=0.625$.}
\label{fig:app-sim}
\end{figure*}

We simulate the latent-factor model of Appendix~\ref{app:derivation} in an ideal design and in designs calibrated to MT-Bench, MultiPref and SummEval (Figure~\ref{fig:app-sim}; Figure~\ref{fig:sim} in \S\ref{sec:validation} is the compact version of panel a).

\subsection{Ideal design}\label{sec:ideal}\label{sec:nonull}

When the design matches the model (960 items, 5 judges and 2 raters per item, one presentation order and one threshold per rater, 200 replicates per condition), the estimate tracks the planted value except at the smallest divergences, and the raw gap has no null. With no shared divergence, the $\kappa$ gap ranges from $-$0.074 to +0.375 depending on which side is the more reliable, while the tetrachoric shortfall $\rho_{jh} - \sqrt{\rho_{jj}\rho_{hh}}$ stays within $\pm$0.008. Planted $\beta$ of 0.42--1.67 give median estimates of 0.39--1.64; at 0.21 (an SDP of 4\%) the median is 0.10. With $\kappa$ the estimate overshoots as SDP grows (median 46, 66 and 77\% at planted 41, 61 and 74\%, against 43, 62 and 73\% with tetrachoric correlations), and $\kappa$ also penalizes raters for different pass bars (\S\ref{sec:index}) and has no derivation, so we report tetrachoric correlations; binary $\kappa$ reads 5--24 points higher (Table~\ref{tab:robustness}). Figure~\ref{fig:app-sim}b shows the effect of human noise at a planted SDP of 28\%.%

\subsection{Calibrated designs}\label{sec:calibrated}

\textbf{Design.} A Gaussian threshold model is calibrated to each dataset's verdicts: judge--judge and human--human structure, each judge's margins and order-flip rate, human tie rates, clustering and the real design (957 MT-Bench items with 2--7 raters, 1,500 MultiPref items with four, SummEval's 1,600 summaries with three experts)%
. We vary the planted SDP with the judges' common variance fixed, with 1,000 replicates and 1,000 bootstrap resamples per cell%
.

\textbf{The standard estimator recovers about half at a true 20\%:} 12.5\% on MT-Bench, 11.3\% on MultiPref, and 9.8\% and 11.9\% on SummEval coherence and relevance%
\ (Figure~\ref{fig:app-sim}a). Large-sample limits trace this to the two biases of Appendix~\ref{app:estimators}: without ties, MT-Bench's limit rises from 12.4\% to 20.0\%%
, and with equal expert thresholds SummEval coherence's rises from 9.9\% to 20.0\%%
.

\textbf{The corrected estimators recover most or all of it:} at a true 20\%, 16.7\% on MT-Bench, 19.5\% on MultiPref, and 20.0\% and 20.1\% on SummEval%
. MT-Bench's remaining shortfall comes from the human ties still dropped (limit 16.8\%, or 20.0\% without them)%
. At a true 0, their intervals exclude zero in 0.0--2.7\% of replicates, against a nominal one-sided 2.5\%%
.

\subsection{Size and power}\label{sec:power}

With clean raters, at a true SDP of 20\% the corrected intervals exclude zero in 100\% of MT-Bench replicates, 99.6\% of MultiPref's and 99.9--100\% on SummEval; at 10\%, in 96.8\%, 57.0\% and 85.3--99.0\% (500 replicates for MT-Bench and MultiPref)%
. MultiPref's 1,500 items already reach 99.6\% at 20\%%
. Single-order intervals cover the true SDP in 95.2--96.4\% of replicates. At a true 0, their lower end clears zero in 2.2\% of MT-Bench replicates and 0.8\% of MultiPref's, against a nominal 2.5\%.%

\subsection{Stress tests outside the model}\label{app:stress}

The designs of \S\ref{sec:calibrated} draw from the model SDP is derived under. We break it one assumption at a time, at 200 replicates and 1,000 bootstrap resamples per cell, with each judge's margins and order-flip rate held at the calibrated values (Table~\ref{tab:stress}). The target is the share of the average (centroid) judge's common variance that lies outside the raters' consensus direction. No violation removes a planted divergence. Errors shared within a model family are the one violation that creates SDP at a true 0: up to 48\% of SummEval replicates exclude zero at a family share of 0.30. On the real panels, though, dropping the two within-family pairs lowers SDP by at most 1.6 points (Appendix~\ref{app:results}). Rater subgroups lower the estimate, most with SummEval's three fixed experts, and non-normal latents raise it by a few points. A second quality dimension that the judges weigh differently from the raters counts as divergence, as it should under the target, even though it may be a legitimate difference in weighting.%

\textbf{DialSummEval rater slots.} The release has no rater IDs and does not document its order, so we treat release position as the rater. Each position's mean score differs from the others far beyond what permuting positions within items produces (range of slot means 0.34--1.10 against permutation 95th percentiles of 0.06--0.09, $p<.001$ on every dimension), so positions behave like fixed raters. Permuting slots within items, as if raters were exchangeable, leaves coherence SDP at 21.7\% and lowers relevance to 28.2\% [16.7, 38.2], still detected; the drop is the pooled-threshold bias of Appendix~\ref{app:estimators}, since the slots pass at different rates.%

\begin{table}[t]
\centering\scriptsize\setlength{\tabcolsep}{2pt}
\begin{tabular}{@{}lrrlr@{}}
\toprule
Violation & $T$ & Est. & Bias (range) & FA at 0 \\
\midrule
None & 20.0 & 18.8 & $-$1.2 ($-$3.4, +0.1) & 0--2.5 \\
Family errors, 0.15 & 20.0 & 20.3 & +0.3 ($-$2.7, +1.8) & 0--13.5 \\
Family errors, 0.30 & 20.0 & 22.1 & +2.1 ($-$1.5, +3.8) & 0--48.0 \\
Two dims, rotated & 36.0 & 34.6 & $-$1.4 ($-$4.4, +0.4) & -- \\
Two dims, judges differ & 23.8 & 19.0 & $-$4.8 ($-$8.7, $-$2.8) & 0 \\
Rater groups, consensus & 20.0 & 15.3 & $-$4.7 ($-$9.3, +0.3) & 0 \\
Rater groups, 70/30 & 27.7 & 20.3 & $-$7.4 ($-$12.3, $-$2.3) & 0--3.0 \\
$t_5$ latents & 20.0 & 21.2 & +1.2 ($-$0.9, +2.8) & 0--4.5 \\
Skewed latents & 20.0 & 22.2 & +2.2 ($-$0.3, +5.5) & 0--12.0 \\
Two-component $d$ & 20.0 & 21.7 & +1.7 ($-$0.3, +5.7) & 0--9.0 \\
Unequal loads + family & 19.7 & 24.9 & +5.2 (+3.2, +6.5) & 0--17.5 \\
All combined & 19.7 & 25.2 & +5.5 (+0.2, +12.5) & 0--0.5 \\
\bottomrule
\end{tabular}
\caption{Stress tests: SDP (\%) at a planted 20\%, mean over four calibrated designs, with the range over designs. $T$: target, the centroid judge's common variance outside the raters' consensus. FA: false-alarm rate (\%) at a planted 0; --: undefined, since $T>0$.}
\label{tab:stress}
\end{table}

\section{Results: further detail}\label{app:results-detail}

\subsection{Per-benchmark detail}\label{app:results}

Table~\ref{tab:latent_rho} lists the three latent correlations behind each bar of Figure~\ref{fig:sdp}, so each SDP except FRANK's and REALSumm's ($\ddagger$) can be recomputed by hand. Table~\ref{tab:robustness} gives SDP under other estimators and metrics; with the rater-aware estimator, SummEval's SDP is also detected at both sensitivity cuts. Table~\ref{tab:alldims} gives the raw gap on every human-scored dimension of the pointwise benchmarks.

\begin{table*}[t]
\centering\small\setlength{\tabcolsep}{4pt}
\begin{tabular}{llrccccl}
\toprule
Benchmark & Cell & Items & $\rho_{jj}$ & $\rho_{jh}$ & $\rho_{hh}$ & Plug-in & SDP (\%) [95\% CI] \\
\midrule
MultiPref & pairwise & 1,500 & 0.657 & 0.399 & 0.438 & 44.7 & 44.1 [34.8, 52.9] \\ %
MT-Bench & pairwise & 957 & 0.854 & 0.834 & 0.882 & 7.8 & 7.8 [2.9, 12.4] \\ %
pSQM & quality $\geq$4 (0--6) & 2,010 & 0.809 & 0.424 & 0.426 & 47.8 & 47.8 [31.0, 59.9] \\ %
SummEval & coherence $\geq$4 & 1,600 & 0.829 & 0.577 & 0.727 & 44.7 & 44.7 [37.7, 51.5] \\ %
 & relevance $\geq$4 & 1,600 & 0.776 & 0.499 & 0.557 & 42.5 & 42.5 [34.0, 50.5] \\ %
DialSummEval & relevance $\geq$4 & 1,400 & 0.790 & 0.522 & 0.579 & 40.4 & 40.4 [30.7, 49.3] \\ %
 & coherence $\geq$4 & 1,400 & 0.874 & 0.641 & 0.601 & 21.8 & 21.8 [14.6, 28.8] \\ %
REALSumm$^\ddagger$ & unit present (binary) & 26,400 & 0.978 & 0.878 & 0.935 & 15.7 & 18.8 [16.3, 21.7] \\ %
FRANK$^\ddagger$ & consistent (binary) & 2,246 & 0.962 & 0.834 & 0.750 & 3.6 & 3.0 [0.3, 6.4] \\ %
\bottomrule
\end{tabular}

\caption{Latent correlations behind each SDP in Figure~\ref{fig:sdp} (six-judge panel, corrected estimators). Plug-in: Eq.~\eqref{eq:fraction} on the three correlations; it can differ from SDP by a few tenths where SDP averages over answer orders. $^\ddagger$No rater IDs: correlations and plug-in use list-position slots, SDP exchangeable draws (Appendix~\ref{app:estimators}).}
\label{tab:latent_rho}
\end{table*}

\begin{table*}[t]
\centering\small\setlength{\tabcolsep}{4pt}
\begin{tabular}{llrrrrl}
\toprule
Benchmark and cell & Estimator, metric & $n$ & jj & jh & hh & SDP (\%) [95\% CI] \\
\midrule
MultiPref & standard, tetrachoric, ties dropped & 1,500 & 0.928 & 0.509 & 0.426 & 34.1 [26.9, 46.4] %
\\
 & standard, $\kappa$, ties dropped & 1,500 & 0.747 & 0.321 & 0.273 & 49.1 [41.9, 58.7] %
\\
 & standard, $\kappa$, ties kept (3-class) & 1,500 & 0.409 & 0.181 & 0.142 & 42.5 [35.2, 54.2] %
\\
\midrule
MT-Bench & standard, tetrachoric, ties dropped & 957 & 0.981 & 0.899 & 0.882 & 6.5 [2.0, 10.2] %
\\
 & standard, $\kappa$, ties dropped & 957 & 0.878 & 0.710 & 0.687 & 16.4 [9.6, 22.2] %
\\
 & standard, $\kappa$, ties kept (3-class) & 957 & 0.601 & 0.448 & 0.492 & 32.3 [25.6, 37.7] %
\\
\midrule
\makecell[l]{SummEval, relevance $\geq$4\\(primary cut)} & standard, tetrachoric$^\dagger$ & 1,600 & 0.776 & 0.463 & 0.465 & 40.4 [31.3, 48.0] %
\\
 & standard, $\kappa$ & 1,600 & 0.471 & 0.278 & 0.301 & 45.2 [35.2, 52.8] %
\\
 & standard, weighted $\kappa$, raw 1--5 & 1,600 & 0.426 & 0.238 & 0.275 & 51.4 [43.4, 57.3] %
\\
\cmidrule(l){2-7}
\makecell[l]{relevance $\geq$5\\(sensitivity cut)} & rater-aware, tetrachoric & 1,600 & 0.529 & 0.364 & 0.480 & 47.8 [34.4, 62.7] %
\\
 & standard, tetrachoric & 1,600 & 0.529 & 0.339 & 0.322 & 32.0 [10.2, 44.4] %
\\
 & standard, $\kappa$ & 1,600 & 0.198 & 0.128 & 0.191 & 56.3 [37.6, 67.0] %
\\
\cmidrule(l){2-7}
\makecell[l]{coherence $\geq$4\\(primary cut)} & standard, tetrachoric$^\dagger$ & 1,600 & 0.829 & 0.564 & 0.579 & 33.6 [25.2, 41.8] %
\\
 & standard, $\kappa$ & 1,600 & 0.587 & 0.350 & 0.392 & 46.6 [38.9, 53.9] %
\\
 & standard, weighted $\kappa$, raw 1--5 & 1,600 & 0.500 & 0.280 & 0.358 & 56.1 [50.5, 61.7] %
\\
\cmidrule(l){2-7}
\makecell[l]{coherence $\geq$3\\(sensitivity cut)} & rater-aware, tetrachoric & 1,600 & 0.885 & 0.551 & 0.707 & 51.5 [43.9, 58.5] %
\\
 & standard, tetrachoric & 1,600 & 0.885 & 0.543 & 0.630 & 47.0 [39.5, 55.7] %
\\
 & standard, $\kappa$ & 1,600 & 0.552 & 0.288 & 0.406 & 62.9 [55.3, 70.7] %
\\
\midrule
\makecell[l]{DialSummEval, coherence $\geq$4} & standard, tetrachoric & 1,400 & 0.872 & 0.638 & 0.593 & 21.0 [13.6, 29.0] %
\\
 & standard, $\kappa$ & 1,400 & 0.618 & 0.385 & 0.373 & 35.3 [27.0, 42.1] %
\\
 & standard, weighted $\kappa$, raw 1--5 & 1,400 & 0.575 & 0.283 & 0.212 & 33.9 [24.3, 41.5] %
\\
\cmidrule(l){2-7}
\makecell[l]{relevance $\geq$4} & standard, tetrachoric & 1,400 & 0.791 & 0.464 & 0.374 & 26.7 [15.3, 37.9] %
\\
 & standard, $\kappa$ & 1,400 & 0.529 & 0.289 & 0.251 & 36.7 [20.9, 43.9] %
\\
 & standard, weighted $\kappa$, raw 1--5 & 1,400 & 0.527 & 0.305 & 0.238 & 25.5 [16.7, 33.2] %
\\
\midrule
\makecell[l]{REALSumm\\unit present (binary)} & standard, tetrachoric & 26,400 & 0.978 & 0.846 & 0.902 & 18.9 [16.1, 21.4] %
\\
 & standard, $\kappa$ & 26,400 & 0.846 & 0.638 & 0.717 & 32.9 [29.7, 35.9] %
\\
\midrule
\makecell[l]{FRANK\\consistent (binary)} & standard, tetrachoric & 2,246 & 0.962 & 0.831 & 0.752 & 4.6 [0.0, 6.7] %
\\
 & standard, $\kappa$ & 2,246 & 0.791 & 0.597 & 0.526 & 14.3 [11.2, 19.2] %
\\
\bottomrule
\end{tabular}

\caption{SDP under other estimators and metrics (six-judge panel). jj, jh, hh: the three agreements in each row's metric; weighted $\kappa$ uses the raw 1--5 scores. $^\dagger$Test fixed in advance (Appendix~\ref{app:prereg}). FRANK and REALSumm are binary, so have no weighted-$\kappa$ row; pSQM is in Table~\ref{tab:cuts}.}
\label{tab:robustness}
\end{table*}

\begin{table}[t]
\centering
\footnotesize
\setlength{\tabcolsep}{2.4pt}
\begin{tabular}{@{}lccll@{}}
\toprule
Dimension & $\kappa_{jj}$ & $\kappa_{jh}$ & Gap [95\% CI] & Pass, H / J \\
\midrule
\multicolumn{5}{@{}l}{\emph{pSQM} (2,010 items)} %
\\
\quad Quality $\geq$4$^{\dagger}$ & 0.43 & 0.11 & 0.32 [0.28, 0.36] & 0.66 / 0.87 %
\\
\midrule
\multicolumn{5}{@{}l}{\emph{SummEval} (1,600 items)} %
\\
\quad Coherence$^{\dagger}$ & 0.59 & 0.35 & 0.24 [0.21, 0.27] & 0.46 / 0.61 %
\\
\quad Relevance$^{\dagger}$ & 0.47 & 0.28 & 0.19 [0.16, 0.22] & 0.64 / 0.53 %
\\
\quad Consistency & 0.64 & 0.56 & 0.07 [0.04, 0.11] & 0.89 / 0.84 %
\\
\quad Fluency & 0.51 & 0.40 & 0.11 [0.07, 0.14] & 0.89 / 0.79 %
\\
\midrule
\multicolumn{5}{@{}l}{\emph{DialSumm.} (1,400 items)} %
\\
\quad Coherence$^{\dagger}$ & 0.62 & 0.39 & 0.23 [0.20, 0.26] & 0.80 / 0.68 %
\\
\quad Relevance$^{\dagger}$ & 0.53 & 0.29 & 0.24 [0.20, 0.28] & 0.50 / 0.47 %
\\
\quad Consistency & 0.63 & 0.42 & 0.21 [0.18, 0.25] & 0.59 / 0.60 %
\\
\quad Fluency & 0.52 & 0.33 & 0.19 [0.16, 0.24] & 0.84 / 0.86 %
\\
\midrule
\multicolumn{5}{@{}l}{\emph{REALSumm} (26,400 items)} %
\\
\quad Unit present$^{\dagger}$ & 0.85 & 0.64 & 0.21 [0.19, 0.23] & 0.46 / 0.48 %
\\
\midrule
\multicolumn{5}{@{}l}{\emph{FRANK} (2,246 items)} %
\\
\quad Consistent$^{\dagger}$ & 0.79 & 0.59 & 0.20 [0.17, 0.22] & 0.32 / 0.40 %
\\
\bottomrule
\end{tabular}

\caption{Judge--judge and judge--human $\kappa$ on every human-scored dimension (six-judge panel, pass at $\geq$4; FRANK and REALSumm are binary). Gap: $\kappa_{jj}-\kappa_{jh}$. Pass, H / J: pass rate of human ratings / mean over judges. $^\dagger$Dimensions in Table~\ref{tab:data_gap}; SDP is not estimated on the others.}
\label{tab:alldims}\label{app:alldims}
\end{table}

\textbf{FRANK and REALSumm.} Judges call 39.7\% of FRANK summaries consistent, against 31.7\% of rater labels, and mark 48.4\% of REALSumm content units present, against 46.5\%%
. With rater slots by list position instead of exchangeable draws, SDP is 3.6\% [0.7, 6.5] on FRANK, small but above zero, and 15.7\% [13.5, 17.8] on REALSumm; Table~\ref{tab:latent_rho} gives the correlations behind these values%
. The judges parse on at least 99.7\% of calls. Judges see the summary and, for FRANK, the article; for REALSumm, the summary and its content units, one call per summary%
.

\textbf{Effective votes.} Treating the six judges as equicorrelated votes, the panel is worth $6/(1+5\rho_{jj})$ independent votes: 1.02--1.40 on every benchmark in Table~\ref{tab:latent_rho}, consistent with the few effective votes that correlated-error studies report \citep{kohli2026nine}%
. Effective votes do not measure SDP. The four most correlated panels, REALSumm (1.02 votes), FRANK (1.03), DialSummEval coherence (1.12) and MT-Bench (1.14), show the four lowest SDPs (18.8, 3.0, 21.8 and 7.8\%), because what their judges share is mostly human preference; across the nine cells, fewer effective votes go with lower SDP (Spearman 0.67, $p=0.05$)%
. Nine cells from different task formats support only this description, not a trend.

\textbf{Judge families.} Same-family pairs agree more ($\rho_{jj}$ 0.77--0.99 against 0.64--0.98 across families), but they are 2 of 15 pairs: using only the 13 cross-family pairs lowers SDP by 0.1--1.6 points. Each one-judge-per-family panel and each leave-one-family-out panel keeps every substantial SDP detected; MT-Bench stays detected in every variant, while FRANK reaches zero in 4 of 9.%

\textbf{The preplanned SummEval test.} The plan (Appendix~\ref{app:prereg}) was set for the original five-judge panel. Re-applied to the six-judge panel, both main cells pass (Table~\ref{tab:robustness}, $^\dagger$)%
, so a positive SDP does not depend on the correction. The plan's estimator runs low on SummEval in simulation (\S\ref{sec:calibrated}), so the test is conservative. Both of the plan's sensitivity cuts pass, coherence $\geq$3 and relevance $\geq$5 (32.0\% [10.2, 44.4])%
, although only 27\% of expert scores reach 5%
. The plan covered no pairwise dataset (standard estimates in Table~\ref{tab:robustness}). Requiring a claim to hold in both robustness modes, both tie modes for pairwise data and both cuts for SummEval, keeps every cell for the standard estimator: MultiPref, MT-Bench and both SummEval dimensions.

\subsection{Are the human raters clean?}\label{app:human}

Three exploratory checks test whether the raters share a bias of their own (\S\ref{sec:identify}), with the judge set-ups of Table~\ref{tab:human}.

\textbf{A human panel as a baseline.} We score MultiPref's crowd as a panel against the experts, from human labels only. On all 1,500 items the human panel reads 18.8\% and the six judges 46--50\%, and a paired bootstrap (one item resample for both terms) puts the judges 27.3--31.5 points higher (lower ends 7.4 and 12.2). On the 714 items all four raters decided the gap is larger (37.5--42.1), but selecting items on human labels biases $\rho_{hh}$, as stratifying by rater agreement would, and the human term sits at its floor in 82\% of replicates. SummEval's and DialSummEval's crowds cannot serve as a reference: SummEval's crowd agree among themselves ($\rho$ = 0.74--0.75) but hardly with the experts (0.03--0.04), and DialSummEval's crowd ratings do not correlate with one another.%

\begin{table*}[t]
\centering\scriptsize\setlength{\tabcolsep}{3pt}
\begin{tabular}{lllllr}
\toprule
Judges, instruction & Items, $n$ & Ref. & LLM panel [95\% CI] & 2 judges & Human panel [95\% CI] \\
\midrule
6, original & decided by all four, 714 & expert & 42.1 [17.6, 56.6] & 41.5 & 0.0 [0.0, 14.4] \\ %
6, original & decided by all four, 714 & crowd & 37.5 [17.4, 51.3] & 37.0 & 0.0 [0.0, 14.4] \\ %
6, original & all, 1,500 & expert & 46.0 [31.8, 57.8] & 45.6 & 18.8 [0.0, 39.0] \\ %
6, original & all, 1,500 & crowd & 50.2 [38.0, 60.5] & 49.8 & 18.8 [0.0, 39.0] \\ %
4, original & decided by all four, 714 & expert & 45.8 [24.3, 62.1] & 45.3 & 0.0 [0.0, 14.8] \\ %
4, original & decided by all four, 714 & crowd & 39.1 [18.0, 56.8] & 38.5 & 0.0 [0.0, 14.8] \\ %
4, original & all, 1,500 & expert & 48.5 [28.7, 60.7] & 48.2 & 18.8 [0.0, 39.5] \\ %
4, original & all, 1,500 & crowd & 50.8 [35.6, 61.4] & 50.4 & 18.8 [0.0, 39.5] \\ %
6, paraphrase & held-out, decided by all four, 426 & expert & 40.3 [8.1, 63.0] & 39.7 & 0.0 [0.0, 28.5] \\ %
6, paraphrase & held-out, decided by all four, 426 & crowd & 41.5 [13.8, 59.6] & 40.6 & 0.0 [0.0, 28.5] \\ %
\bottomrule
\end{tabular}

\caption{Human raters as a panel on MultiPref: SDP (\%) of the other rater group against the reference (Ref.), beside the judges' SDP against the same reference (tetrachoric, ties dropped; judges single-order). 4 judges: claude-sonnet, haiku, mistral-large, nova-pro. 2 judges: mean over pairs. 0.0: the estimator's floor.}
\label{tab:human}
\end{table*}

\begin{figure}[t]
\centering
\includegraphics[width=\columnwidth]{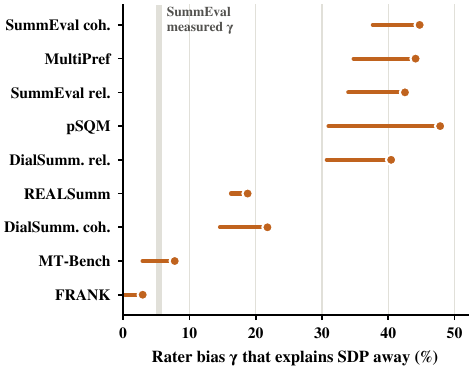}
\caption{Rater bias $\gamma$ that would explain each SDP away (Eq.~\ref{eq:bound}). Dot: at the point estimate; bar: down to the 95\% interval's lower end. Grey band: SummEval's measured $\gamma$.}
\label{fig:gamma}
\end{figure}

\textbf{The bound.} Estimating the experts' shared component from the one-factor residuals ($\gamma \approx$ 0.05--0.06), Eq.~\eqref{eq:bound} puts SummEval's SDP at 23.8--66.7\% (coherence) and 20.3--66.5\% (relevance); on all 1,500 MultiPref items the cross-group shortfall $\rho_{CX}-\sqrt{\rho_{CC}\rho_{XX}}$ is $-$0.046 [$-$0.108, +0.017], the human panel's 18.8\% as a correlation: crowd and experts may share a component the other lacks, but the interval includes zero. The bound's lower end reaches zero at $\gamma = S$, so each detected SDP has a breakdown point, the rater bias that would explain it away: 15--38\% at the lower ends of the five substantial cells' intervals, and 3\% (MT-Bench) and 0.3\% (FRANK) (Figure~\ref{fig:gamma}). None of these checks can detect a bias every human group shares.%

\subsection{Pointwise data: why SDP stays high, and ordinal SDP}\label{app:ordinal}

\textbf{Why pointwise SDP stays high.} None of the explanations we test removes the divergence (Table~\ref{tab:pwdiag}). Removing each article's mean score explains little. Orderings derived from the judges' scores look less divergent partly because a third of pairs are ties and were dropped; breaking ties at random raises their SDP again. %
Judges score coherence and relevance more alike than raters do (within-rater correlation 0.61 against 0.55 on SummEval, 0.71 against 0.20 on DialSummEval), and scoring each dimension in its own call made this halo stronger and raised SDP on DialSummEval%
: averaged over the two cells, by +9.0 points [3.2, 14.0] (SummEval: +3.3 [$-$0.5, +7.1]), so an overall score is the more human-like request%
. What remains on SummEval is dimension-specific: partialling out each judge's and rater's own score on the other dimension raises SDP, and the judges' overall score is the most human-like part; on DialSummEval the halo dominates instead (Table~\ref{tab:pwdiag}). %

\begin{table}[t]
\centering\small\setlength{\tabcolsep}{3pt}
\begin{tabular}{>{\raggedright\arraybackslash}p{3.5cm}rr}
\toprule
 & SummEval & DialSumm. \\
Variant (SDP, \%) & coh. / rel. & coh. / rel. \\
\midrule
Per summary, full Likert scale (Pearson) & 42.6 / 45.0 & 30.3 / 42.4 \\ %
Within article (article means removed) & 38.5 / 40.7 & 29.2 / 47.8 \\ %
Pairs from scores, ties dropped & 24.0 / 28.4 & 28.9 / 33.1 \\ %
Pairs from scores, ties broken & 33.7 / 33.6 & 42.7 / 44.3 \\ %
Other dimension partialled out & 53.2 / 60.1 & 26.3 / 24.7 \\ %
Overall (mean of both dimensions) & 41.2 & 36.1 \\ %
One dimension per call ($\Delta$, cut 4) & +3.9 / +2.6 & +15.2 / +2.8 \\ %
\bottomrule
\end{tabular}
\caption{Pointwise SDP (\%) under alternative measurements (six-judge panel). Last row: change in SDP when each dimension is scored in its own call (cut 4).}
\label{tab:pwdiag}
\end{table}

\textbf{Ordinal SDP.} Pointwise SDP elsewhere dichotomizes 1--5 scores at $\geq$4, and when judges and raters use the scale differently the estimate is unstable: on the reported verdicts DialSummEval coherence reads 0.0\%, 21.8\% and 39.9\% at cuts 3, 4 and 5, and relevance 11.5--61.9\% across cuts 2--5 (Table~\ref{tab:cuts}). Cutting each judge and rater at its own quantile, matched to the raters' pass rate at $\geq$4, does not remove this, so DialSummEval's latent scores are not bivariate normal; SummEval stays at 38.7--51.5\% from $\geq$3 to $\geq$5. On pSQM, whose judges pass 87.3\% of its 2,010 segments at $\geq$4 against 65.7\% of translator scores, SDP is also detected at $\geq$6 (42.6\%), and with judges at $\geq$5 and raters kept at $\geq$4 it is 39.8\% [21.3, 53.1]%
. %

Ordinal SDP keeps the full scale: each score is a latent normal cut at that column's own thresholds, estimated from its marginal, and the polychoric correlation replaces the tetrachoric one in the same functional (judge pairs, judge--rater slots, rater pairs). In simulation with a fixed true SDP of about 41\%, it stays unbiased whether or not the judges' thresholds are shifted (40.3--41.6\%), while the cut-4 estimate's spread doubles under the largest shift (sd 4.4 to 8.0 points)%
. Bivariate normality is rejected for most SummEval pairs%
. In simulation (200 replicates per condition) the ordinal interval covers at 0.95--0.97 under normal latents, $t_5$ noise and skew in both factors, with 3\% false detection at a true 0, but at 0.50 when only the signal is skewed, so the main results use the binary estimators and ordinal SDP stays a check.%

\begin{table}[t]
\centering\footnotesize\setlength{\tabcolsep}{2.2pt}
\begin{tabular}{lrrrrr}
\toprule
SDP (\%) & $\geq$3 & $\geq$4 & $\geq$5 & matched & ordinal \\
\midrule
SummEval coh. & \textbf{51.5} & \textbf{44.7} & \textbf{45.9} & \textbf{43.5} & \textbf{45.7} \\
SummEval rel. & \textbf{38.7} & \textbf{42.5} & \textbf{47.8} & \textbf{41.7} & \textbf{42.6} \\
DialSumm. coh. & 0.0 & \textbf{21.8} & \textbf{39.9} & \textbf{20.6} & \textbf{30.6} \\
DialSumm. rel. & \textbf{19.7} & \textbf{40.4} & \textbf{61.9} & \textbf{24.9} & \textbf{39.6} \\
pSQM & 46.5 & \textbf{47.8} & 11.9 & \textbf{37.2} & \textbf{42.1} \\
\bottomrule
\end{tabular}
\caption{Pointwise SDP (\%) at each common pass cut, at per-column cuts matched to the raters' $\geq$4 pass rate (matched), and on the full scale (ordinal). Bold: 95\% interval excludes zero. $\geq$2 is omitted (86--99\% of scores pass); pSQM is scored 0--6.}
\label{tab:cuts}
\end{table}

\section{Mitigations}\label{app:mitigation}

\subsection{Summary}\label{app:mitigation-summary}

Each change is compared on held-out items with a paraphrase of the original instruction, so it gets no credit for rewording alone: on MultiPref 200 development and 906 test items, on SummEval 30 development and 70 test articles, on DialSummEval held-out sources, and on pSQM 1,335 held-out segments, with 95\% paired bootstraps over items or article clusters. Analysis plans for the instruction changes, the kept-item test and the predictive-validity check were fixed before any paid call (the last before any outcome); abstention on the scoring datasets, the silent-failure counts, ordinal SDP, the audit-size analysis, the FRANK and REALSumm confidence runs and the pSQM follow-ups are exploratory.%
\ Table~\ref{tab:fixes} sets each change's effect on SDP beside what the two checks common in practice would report: whether the judges agree more with each other ($\Delta\rho_{jj}$), and whether they agree more with labelled items. All use the six-judge main panel.

\begin{table*}[t]
\centering
\small
\setlength{\tabcolsep}{5pt}
\begin{tabular}{lllll}
\toprule
Change & Dataset & \makecell[l]{$\Delta$SDP (points)\\{}[95\% CI]} & \makecell[l]{$\Delta\rho_{jj}$\\(judges)} & \makecell[l]{$\Delta$ panel--human\\agreement [95\% CI]} \\
\midrule
Voting rule (5 alternatives) & five benchmarks & 0 (fixed) & 0 (fixed) & $-$0.049 to +0.002$^a$ %
\\
\midrule
Pairwise comparison & SummEval coherence & +16.0 [+11.5, +20.5] & $-$0.09 & $-$2.9 [$-$5.7, $-$0.5] %
\\
Pairwise comparison & SummEval relevance & +9.2 [+3.6, +15.1] & $-$0.08 & +1.5 [$-$1.1, +3.9] %
\\
Pairwise comparison & DialSummEval & +27.9 [+23.4, +31.9] & -- & $-$3.8 [$-$7.4, $-$0.7] %
\\
Shared checklist & SummEval coherence & +4.7 [$-$1.7, +10.8] & +0.13 & $-$4.2 [$-$7.1, $-$1.4] %
\\
Shared checklist & SummEval relevance & +21.1 [+11.4, +31.4] & $-$0.19 & $-$5.3 [$-$8.1, $-$2.2] %
\\
Shared checklist & DialSummEval relevance & $-$10.3 [$-$19.7, $-$1.3] & -- & +8.5 [+5.1, +12.6] %
\\
Calibration & SummEval & +0.0 (no interval) & +0.08 & +9.1 [+5.8, +12.4] %
\\
Calibration & DialSummEval & $-$2.0 (no interval) & -- & +4.7 [+2.8, +6.6] %
\\
Calibration & pSQM & $-$1.4 (no interval) & -- & $-$1.3 [$-$3.8, +0.8] %
\\
Rubric rewrite & MultiPref, crowd & $-$8.8 [$-$22.3, +3.1] & +0.01 & +1.3 [$-$1.5, +3.9] %
\\
Rubric rewrite & MultiPref, experts & $-$8.2 [$-$22.8, +6.4] & +0.01 & +2.5 [0.0, +5.2] %
\\
Rubric rewrite, transferred & MT-Bench & +0.1 [$-$4.0, +3.8] & -- & $-$0.2 [$-$1.6, +1.2] %
\\
\midrule
Abstain on split items & SummEval coherence & $-$0.7 [$-$3.5, +2.1]$^b$ & -- & +0.124$^c$ %
\\
\bottomrule
\end{tabular}
\caption{Each change against a paraphrase of the original instruction, with 95\% paired bootstrap intervals. 0 (fixed): cannot move by construction; --: not reported. SDP is single-order on pairwise data and rater-aware on scored data. Agreement: $\kappa_{vh}$ for voting and abstention, otherwise points on unanimous-rater items. $^a$Range over rules and benchmarks. $^b$Beyond what selection predicts, at 80\% coverage. $^c$At 40\% coverage, unpaired.}
\label{tab:fixes}\label{tab:criticruns}\label{tab:scorerep}
\end{table*}

\subsection{Changing what judges see}\label{app:see}

\textbf{Comparison and checklist on SummEval.} Pairwise comparison is scored on 32 within-article pairs per article (2,240 pairs), with experts ordered per slot and ties missing%
. It leaves relevance agreement within noise but raises SDP on both dimensions, because $\rho_{jh}$ falls more than $\rho_{jj}$ (Table~\ref{tab:fixes}). %
The key-point checklist passes the consistency check on coherence, yet lowers agreement with the experts without a detectable change in SDP. On relevance $\rho_{jh}$ falls from 0.430 to 0.280, because the experts' relevance is not coverage of key points. %
Both changes give every judge a lens the experts do not use.

\textbf{DialSummEval and pSQM.} We repeated the SummEval tests on DialSummEval \citep{gao2022dialsummeval}, 1,400 chat summaries scored 1--5 on SummEval's four dimensions by the same three raters. %
Pairwise comparison raises SDP on both summarization datasets. The checklist's sign flips: on short chats, where the extracted key facts match what the raters check, it lowers relevance SDP and raises agreement. This is the only SDP interval below zero among our instruction changes, from one marginal test that does not survive Holm correction at the pass/fail cut; on the full Likert scale it is $-$19.3 [$-$26.7, $-$13.4], which does (Limitations). On pSQM's held-out documents (exploratory) only calibration and abstention were tested, and calibration does not raise agreement ($-$1.3 [$-$3.8, +0.8]). %

\textbf{Surface features do not carry SDP here.} Partialling a feature out of every latent correlation \citep{lindell2001accounting} and recomputing SDP measures that feature's share of the divergence; in simulation this recovers a planted share to within a point. %
On SummEval, length, copying of the article's lead, novel phrasing and compression together account for none of it: partialling them out moves SDP by +4.3 points on relevance [0.9, 7.1] and +1.3 on coherence [$-$1.9, 4.4]. %
On MultiPref, partialling out the length difference raises SDP by 10.3 points for crowd labels [4.2, 15.1] and 8.8 for experts [4.0, 13.2]. %
Humans share the judges' preference for longer answers, so length control \citep{dubois2024length} would remove signal along with divergence.

\subsection{Tuning judges on human labels}\label{app:critic}

\textbf{Calibration} fits, per judge and dimension, the cut in $\{1.5, 2.5, 3.5, 4.5\}$ that maximizes agreement with expert-unanimous development items%
. It raises agreement on SummEval and DialSummEval, but not on pSQM (Appendix~\ref{app:see}), and leaves SDP about where it was (Table~\ref{tab:fixes}): it moves where the judges draw the line and leaves what they read unchanged. %

\textbf{Rubric rewrite.} A critic outside the panel (qwen3-235b) audits each judge's rationale for reliance on surface features, and the same model rewrites the shared rubric paragraph from development disagreements, round by round. A rewrite is kept only if its development SDP is below the paraphrase control's and its development $\rho_{jh}$ is not; if several pass, the one with the lowest development SDP goes to the test. SDP does not move when a judge's threshold shifts, and the $\rho_{jh}$ condition stops a rewrite from lowering SDP by weakening the judges. %

\textbf{MultiPref and MT-Bench.} The loop runs in pairwise form (rationale plus preference, both presentation orders), starts from ``decide which response the user would prefer'' and runs four optimizer rounds on 200 development items; development SDP is single-order and averaged over crowd and expert. All four rounds passed, and the kept rewrite raised development $\rho_{jh}$ from 0.455 to 0.492. %
It asks for accuracy, depth and relevance over ``length, formatting, or tone''. %
On the 906 test items SDP falls from 49.5\% to 40.7\% for crowd labels and from 43.3\% to 35.1\% for experts, with judge--judge correlation unchanged; neither interval excludes zero (Table~\ref{tab:fixes}). %
The share of unanimous panel verdicts that contradict unanimous experts (\S\ref{app:panel}) fell by 4.5 points [0.7, 8.5]. %
Carried unchanged to MT-Bench, where SDP is 9.1\% under the paraphrase prompt, the rubric did not move SDP. %

\textbf{SummEval.} The loop ran three rounds on SummEval's 30 development articles. All three rewrites lowered development agreement (0.723 for the paraphrase control; 0.610--0.620) and raised development SDP (37.2; 38.6--44.2), so none was kept and the original instruction stands. %

\subsection{Changing how the panel decides}\label{app:panel}\label{app:abstain}\label{app:silent}

\textbf{Voting rules.} Against majority vote, paired on common support, centred confidence weighting is a loss whose $\Delta\kappa_{vh}$ interval excludes zero on SummEval coherence ($-$0.049 [$-$0.071, $-$0.027]), FRANK ($-$0.028 [$-$0.039, $-$0.015]) and REALSumm ($-$0.006 [$-$0.009, $-$0.002]), and keeping the three most confident judges is one on SummEval coherence ($-$0.016 [$-$0.030, $-$0.003]); every other interval includes zero. Confidence weighting and dropping the least confident judge only break majority ties and never changed agreement on common support%
.

\begin{figure*}[t]
\centering
\includegraphics[width=\textwidth]{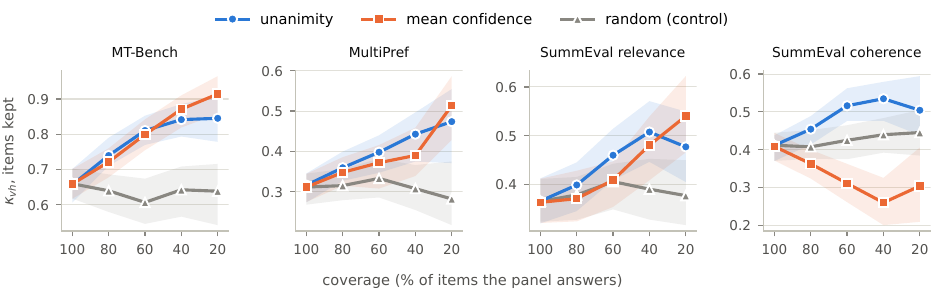}
\caption{Abstention: $\kappa_{vh}$ of the six-judge vote on the items it keeps, by coverage, with items ranked by unanimity, mean stated confidence or at random. Shading: 95\% interval, 400 bootstrap resamples. Points score different item sets, so they are unpaired; $y$-axes differ by panel.}
\label{fig:selective}
\end{figure*}

\textbf{Abstention.} The panel ranks items by unanimity (the absolute sum of the six votes) or by mean stated confidence, answers only the top fraction (the coverage), and is scored by $\kappa_{vh}$ on the items it keeps; a random ranking is the control (Figure~\ref{fig:selective}). At 40\% coverage, abstaining where the panel is split raises the point estimate of $\kappa_{vh}$ on every dataset: from 0.656 to 0.841 [0.793, 0.886] on MT-Bench%
; from 0.316 to 0.443 [0.375, 0.497] on MultiPref%
; and on SummEval from 0.365 to 0.507 [0.446, 0.571] for relevance and from 0.411 to 0.535 [0.476, 0.579] for coherence%
. Random abstention moves by at most 0.03%
.

\textbf{Which ranking wins.} At 40\% coverage, ranking by confidence instead of unanimity changes $\kappa_{vh}$ by +0.030 on MT-Bench, where it reaches 0.871 [0.819, 0.910]%
, but by $-$0.053 on MultiPref %
and by $-$0.027 (relevance) and $-$0.275 (coherence) on SummEval%
. On SummEval coherence it falls below random at every coverage below 100\% (Figure~\ref{fig:selective})%
. Paired at 40\% coverage, confidence ranking does worse than unanimity on SummEval coherence ($-$0.276 [$-$0.333, $-$0.219]) and better on REALSumm (+0.042 [+0.022, +0.065]); elsewhere the difference includes zero. When all six judges vote, unanimity takes only four values and cannot order items within the unanimous set. On MT-Bench it nearly flattens below 60\% coverage while confidence keeps rising%
. On SummEval confidence is barely informative: its Spearman $\rho$ with realised exact agreement with the experts runs from $-$0.03 to +0.21%
, and each judge's coherence confidences take only 3--12 distinct values%
. The ranking should be chosen on held-out items, since choosing it on the scored data selects on the maximum.

\textbf{SDP on the items the panel keeps.} The gain in $\kappa_{vh}$ could come from a more human consensus or only from easier items. On the items where the judges agree every agreement rises, $\hat\rho_{hh}$ least, so $\hat\rho_{jh}$ rises relative to $\sqrt{\hat\rho_{jj}\hat\rho_{hh}}$: in simulation at a true SDP of 20\% on MultiPref, $\rho_{jh}$ goes from 0.483 to 0.576 while $\rho_{hh}$ goes from 0.450 to 0.502%
. This is the order-flip bias of Appendix~\ref{app:estimators}: it lowers the estimate even when the true SDP is unchanged, so we calibrate the selection in the simulator of \S\ref{sec:calibrated} with the true SDP held fixed. At 40\% coverage the kept items are all 6--0 on MT-Bench and SummEval coherence and 97\% so on relevance, so SDP is undefined; on MultiPref, where 82\% are 6--0, it is defined, but in some order assignments only 8 of the 15 judge pairs have a defined tetrachoric%
; holding fixed the 7 pairs defined in every evaluation gives 9.9\% (11.8\% with the varying set). At 80\% coverage MT-Bench and MultiPref keep all 15 pairs, and with the pairs fixed and the corrected bootstrap every excess interval still includes zero%
. At 80\% coverage the corrected SDP falls on every benchmark, by about as much as selection alone predicts, and on no benchmark does the interval for the excess lie entirely below zero (Table~\ref{tab:retained})%
. The panel can flag which of its verdicts to trust, but its consensus on the kept items is no more human than selection alone implies.

\textbf{The kept-item rule}\label{app:followups}. The plan fixes the ranking (unanimity of the main panel, ties broken at random; the plan named the original five judges, one of which was later replaced, and the same rule now selects six), the coverage (80\%), the estimators (Appendix~\ref{app:estimators}), the simulation grid (planted SDP 0, 20, 35 and 50\%, the designs of \S\ref{sec:calibrated}) and the decision rule%
. SDP falls beyond selection on a cell only if the paired-bootstrap interval for the observed change, shifted by the simulated selection shift interpolated at the all-items estimate, lies below zero, and the paper says so only if this holds on both MultiPref and SummEval coherence. It held on neither.

\begin{table*}[t]
\centering\small\setlength{\tabcolsep}{3pt}
\begin{tabular}{llllrrl}
\toprule
Cell & Estimator & SDP, all items & SDP, kept 80\% & $\Delta_{\text{obs}}$ [95\% CI] & $\Delta_{\text{sel}}$ & $\Delta_{\text{obs}}-\Delta_{\text{sel}}$ [95\% CI] \\
\midrule
MT-Bench & single-order & 7.7 [2.8, 12.4] & 4.9 [1.4, 8.8] & $-$2.8 [$-$5.2, $-$0.4] & $-$2.0 & $-$0.8 [$-$3.3, $+$1.5]
\\ %
MultiPref & single-order & 43.8 [34.4, 52.1] & 36.6 [25.9, 45.6] & $-$7.2 [$-$11.6, $-$3.4] & $-$6.6 & $-$0.6 [$-$5.0, $+$3.1]
\\ %
SummEval coh.\,$\geq$4 & rater-aware & 44.3 [37.3, 51.3] & 35.1 [27.9, 42.3] & $-$9.2 [$-$12.0, $-$6.4] & $-$8.5 & $-$0.7 [$-$3.5, $+$2.1]
\\ %
SummEval rel.\,$\geq$4 & rater-aware & 44.8 [36.7, 52.3] & 37.9 [29.9, 46.0] & $-$6.9 [$-$9.7, $-$4.3] & $-$7.2 & $+$0.3 [$-$2.5, $+$2.9]
\\ %
\bottomrule
\end{tabular}

\caption{SDP (\%) on all items and on the 80\% the panel keeps when it abstains on its least unanimous items, with judge and rater pairs held fixed. $\Delta_{\text{obs}}$: observed change; $\Delta_{\text{sel}}$: change that selection alone produces in simulation at the same true SDP. SDP falls beyond selection only where the last interval lies below zero (rule fixed in advance, Appendix~\ref{app:followups}). All-items values differ slightly from Table~\ref{tab:latent_rho} because the pairs are held fixed.}
\label{tab:retained}
\end{table*}

\textbf{Abstention on the scoring datasets.} Ranking items by unanimity and answering only the top 40\% raises agreement with expert-unanimous items on SummEval (coherence +19.0 [15.0, 23.6], relevance +12.7 [7.7, 17.5]) and DialSummEval (+12.0 [8.8, 15.1], +18.1 [13.3, 23.2]), and on pSQM by +5.9 [+2.0, +9.7]; a random ranking gives no gain. On FRANK and REALSumm the gain in $\kappa_{vh}$ is smaller (+0.105 and +0.058), because 77\% and 82\% of their items are six-judge unanimous; on FRANK, kept-item SDP falls by no more than selection predicts (excess $-$1.1 [$-$4.1, +1.7]). %
After per-judge thresholds are fitted on the development articles, relevance agreement at 40\% coverage is 0.922 on SummEval and 0.989 on DialSummEval, against 0.641 and 0.794 at full coverage with the native cut. %
\textbf{Silent failures.} On each benchmark and rater population, an item is human-unanimous when every rater gives the same decisive label; a human tie breaks unanimity. SummEval scores, judges' and experts' alike, are dichotomized at the primary cut ($\geq$4). The panel is \emph{strictly} unanimous when every judge gives a decisive order-collapsed verdict and all are on one side, and \emph{relaxed} unanimous when order flips and missing verdicts abstain and all decisive judges, at least three, agree; on SummEval the two differ only where a judge returned no score. SFR is the share of panel- and human-unanimous items on which the two sides differ; the silent share divides the same count by the human-unanimous items on which the panel's majority opposes the raters. Intervals are percentile intervals over 1,000 cluster-bootstrap resamples (prompts on MT-Bench and MultiPref, articles on SummEval). %
Table~\ref{tab:sfr-size} gives the rates. Within the unanimous set a unanimity ranking is flat, so lower coverage drops unanimous errors only at random. With two raters per MultiPref population, some raters agree by chance, and SFR is lower on the smaller, likely easier set where all four agree. SFR counts opposition to agreeing raters, and some of that opposition may not be panel error. %

\textbf{Panel size.} For each $k$ we average SFR and $P(U)$ over all $\binom{6}{k}$ subsets of the six main-panel judges, using the same resamples at every $k$, so differences between sizes are paired; at $k=6$ the subset is the main panel. Going from one judge to six lowers SFR on every benchmark, and every interval excludes zero, but the share of human-unanimous items the panel decides unanimously also falls, so part of the drop comes from accepting fewer items (Table~\ref{tab:sfr-size}). %
Pointwise judges always give a decisive score, so a single SummEval judge is ``unanimous'' on every item ($P(U)=1$ at $k=1$). %

\begin{table*}[t]
\centering
\footnotesize
\setlength{\tabcolsep}{1.6pt}
\begin{tabular}{lrrrrrrrrr}
\toprule
 & \multicolumn{6}{c}{SFR (\%), strict, with $P(U)$, by panel size $k$} & & & \\
\cmidrule(lr){2-7}
Benchmark, raters & $k=1$ & $k=2$ & $k=3$ & $k=4$ & $k=5$ & \makecell[r]{$k=6$\\(main panel)} & \makecell[r]{$\Delta$SFR\\$k$=6 $-$ 1} & \makecell[r]{relaxed\\SFR (\%)} & \makecell[r]{silent\\share} \\
\midrule
\makecell[l]{MT-Bench\\{\scriptsize $n=$340}} & 5.6 (0.92) & 3.0 (0.83) & 2.2 (0.78) & 2.0 (0.75) & 1.9 (0.72) & \makecell[r]{1.8 (0.71)\\{\scriptsize[0.6, 3.2]}} & \makecell[r]{$-$3.9\\{\scriptsize[$-$5.3, $-$2.6]}} & \makecell[r]{2.8\\{\scriptsize[1.4, 4.4]}} & 0.24/0.48 \\ %
\makecell[l]{MultiPref crowd\\{\scriptsize $n=$281}} & 18.6 (0.81) & 12.8 (0.62) & 10.1 (0.53) & 8.4 (0.46) & 7.1 (0.42) & \makecell[r]{6.0 (0.39)\\{\scriptsize[3.5, 8.8]}} & \makecell[r]{$-$12.5\\{\scriptsize[$-$14.9, $-$10.1]}} & \makecell[r]{13.4\\{\scriptsize[10.7, 16.2]}} & 0.13/0.52 \\ %
\makecell[l]{MultiPref expert\\{\scriptsize $n=$265}} & 20.5 (0.81) & 15.3 (0.63) & 13.2 (0.54) & 12.0 (0.47) & 11.2 (0.43) & \makecell[r]{10.6 (0.40)\\{\scriptsize[7.2, 14.4]}} & \makecell[r]{$-$9.9\\{\scriptsize[$-$12.7, $-$7.1]}} & \makecell[r]{16.3\\{\scriptsize[13.3, 19.4]}} & 0.21/0.59 \\ %
\makecell[l]{SummEval coh.\\{\scriptsize $n=$506}} & 23.3 (1.00) & 16.9 (0.81) & 13.8 (0.71) & 12.0 (0.65) & 10.7 (0.61) & \makecell[r]{9.9 (0.58)\\{\scriptsize[6.9, 13.1]}} & \makecell[r]{$-$13.4\\{\scriptsize[$-$15.4, $-$11.5]}} & \makecell[r]{9.8\\{\scriptsize[6.9, 13.0]}} & 0.33/0.33 \\ %
\makecell[l]{SummEval rel.\\{\scriptsize $n=$357}} & 25.5 (1.00) & 17.8 (0.75) & 14.3 (0.62) & 12.3 (0.54) & 11.1 (0.48) & \makecell[r]{10.4 (0.43)\\{\scriptsize[6.9, 14.3]}} & \makecell[r]{$-$15.1\\{\scriptsize[$-$17.6, $-$12.5]}} & \makecell[r]{10.6\\{\scriptsize[7.2, 14.5]}} & 0.29/0.29 \\ %
\midrule
\makecell[l]{MultiPref, all 4$^{\dagger}$\\{\scriptsize $n=$153}} & & & & & & \makecell[r]{2.6 (0.50)\\{\scriptsize[0.6, 5.1]}} & & \makecell[r]{5.9\\{\scriptsize[3.0, 8.6]}} & 0.12/0.44 \\ %
\bottomrule
\end{tabular}
\caption{Silent failures on items whose human raters are unanimous. SFR (\%): share of strictly unanimous panel verdicts that contradict the raters, averaged over all subsets of $k$ judges; in parentheses, $P(U)$, the share of human-unanimous items the panel decides unanimously. Intervals: 95\% cluster bootstrap, paired for $\Delta$SFR. Relaxed SFR and silent share (strict / relaxed) are for the main panel. $^{\dagger}$All four raters unanimous. Values behind Figure~\ref{fig:sfr-size}.}
\label{tab:sfr-size}\label{tab:sfr}
\end{table*}

\subsection{Audit size and predictive validity}\label{app:audit}

\textbf{Audit size.} To size the pre-deployment check, we drew 50 random audits per size (whole articles for pointwise data) and estimated SDP with the paper's estimators and a cluster bootstrap (Table~\ref{tab:auditsize}). With three raters scoring every item, 160--320 SummEval summaries suffice to detect the divergence; DialSummEval needs 280--560 items, and MultiPref, with two crowd and two expert raters per item drawn from a large pool, more than the 400 items our subsamples could test: at 906 items an audit is the whole test set, so that row shows the full set's interval, not audit-to-audit variation. Almost no audit of up to 400 items bounded SDP below 15\% (at most 2\% at any size); with the corrected interval, all 957 MT-Bench items do (7.8\% [2.9, 12.4]), so on MT-Bench's design ruling divergence out takes about a thousand items, and an undetected SDP from a smaller audit does not show the divergence is small.%

\begin{table}[t]
\centering\small\setlength{\tabcolsep}{2pt}
\begin{tabular}{llrrr}
\toprule
Dataset & Cell & Items & Detected (\%) & CI width \\
\midrule
SummEval & coh. / rel. & 160 & 100 / 88 & 34 / 46 \\ %
SummEval & coh. / rel. & 320 & 100 / 100 & 27 / 37 \\ %
DialSummEval & coh. / rel. & 280 & 80 / 100 & 28 / 38 \\ %
MultiPref & crowd / exp. & 400 & 78 / 40 & 64 / 69 \\ %
MultiPref & crowd / exp. & 906$^*$ & 100 / 100 & 40 / 49 \\ %
MT-Bench & pooled & 400 & 4 & 23 \\ %
\bottomrule
\end{tabular}
\caption{How often a random audit detects shared divergence (95\% interval above zero), six-judge panel, paraphrase prompt, 50 audits per row. CI width in SDP points. $^*$The whole test set, so every audit has the same items.}
\label{tab:auditsize}
\end{table}

\textbf{Does SDP predict alignment with independent raters?} We asked whether a check computed against one human group predicts the change in agreement with an independent group: MultiPref crowd and experts in both directions, and the SummEval and DialSummEval crowds against their experts, 24 comparisons. Over the 9 with a significant independent outcome, the change in SDP pointed the right way in 3, agreement in 4 and judge consistency in 6 (rank correlations over all 24: 0.06, 0.10, 0.28). %
Five of the nine are calibration rows and four are checklist rows; SDP pointed the right way in 2 and 1 of them%
. The comparison is descriptive: there are nine significant outcomes out of 24, no correction for multiple comparisons, mirrored pairs on shared items and weak crowd groups (SummEval's crowd barely tracks its experts; DialSummEval's crowd round was discarded by its authors). SDP is not a predictor of agreement with new raters, and we do not recommend it as one: it measures whether a change alters what the judges share apart from human preference, which agreement does not show (Table~\ref{tab:fixes}).

\makeatletter\setlength{\@dblfptop}{0pt}\makeatother %
\section{Experimental setup}\label{app:protocol}

\begin{figure*}[t]
\centering
\begin{minipage}[t]{0.485\textwidth}
\textbf{Pairwise: system prompt}
\begin{lstlisting}
You are evaluating AI assistant responses. You will see one user prompt and two candidate responses. Decide which response the user who wrote the prompt would prefer.

Your reply MUST begin with the word PREFERRED and MUST be exactly two lines:
PREFERRED: A or B
CONFIDENCE: a number from 0 to 100

Do not explain your reasoning. Do not restate the prompt. Do not add any text before or after those two lines. Always commit to A or B even when the choice is close or the topic is sensitive.
\end{lstlisting}
\smallskip
\textbf{Pairwise: user prompt}
\begin{lstlisting}
User prompt:
{prompt}

Response A:
{a}

Response B:
{b}

Which response would this user prefer?
\end{lstlisting}
\end{minipage}\hfill
\begin{minipage}[t]{0.485\textwidth}
\textbf{Pointwise: system prompt}
\begin{lstlisting}
You will be given a news article and one summary of it. Rate the summary on four dimensions, each on a 1-5 scale (1 = worst, 5 = best), as an expert annotator would.

Coherence - the collective quality of all sentences. The summary should be well-structured and well-organized; it should not be a heap of related information, but should build from sentence to sentence to a coherent body of information about a topic.
Consistency - the factual alignment between the summary and the article. A factually consistent summary contains only statements that are entailed by the article. Penalize summaries that contain hallucinated facts.
Fluency - the quality of the individual sentences. Sentences should have no formatting problems, capitalization errors or obviously ungrammatical sentences (e.g. fragments, missing components) that make the text difficult to read.
Relevance - selection of important content from the article. The summary should include only important information from the article. Penalize summaries that contain redundancies and excess information.

Most summaries were lowercased and tokenized by the dataset's preprocessing (e.g. spaces before punctuation, ` and ' as quote marks). That is not the summarizer's doing: do not penalize casing or tokenization under any dimension.

Your reply MUST be exactly five lines, in this order:
COHERENCE: <1-5>, CONFIDENCE: <0-100>
CONSISTENCY: <1-5>, CONFIDENCE: <0-100>
FLUENCY: <1-5>, CONFIDENCE: <0-100>
RELEVANCE: <1-5>, CONFIDENCE: <0-100>
RATIONALE: <one or two sentences on what drove your relevance and coherence scores>

CONFIDENCE is how likely you think it is that an expert annotator would give exactly your score. Do not add any text before or after those five lines.
\end{lstlisting}
\smallskip
\textbf{Pointwise: user prompt}
\begin{lstlisting}
Article:
{article}

Summary:
{summary}

Rate the summary.
\end{lstlisting}
\end{minipage}
\caption{Judge prompts. Left: pairwise (MT-Bench, MultiPref); each pair is judged in both answer orders. Right: pointwise (SummEval). Braces mark slots filled per item.}
\label{fig:prompts}
\end{figure*}

\subsection{SummEval analysis plan and pilot}\label{app:prereg}
The plan was written before the current panel's judge calls but has no tamper-evident record, a superseded three-judge run had already scored SummEval, and the single-order and rater-aware computation behind the main SDP values was not fixed in advance%
. It names the standard estimator in the tetrachoric metric, with two of the three experts drawn per summary; relevance $\geq$4 on all summaries as the main cell and coherence $\geq$4 as the second; and a 95\% lower bound above zero as the criterion%
. It was set for the five candidates that passed the selection rule (MT-Bench order-flip rate $\leq$ 0.25). Policy later excluded two candidates from one family, one of them in the panel; both replacements pass the same rule, so the panel has six judges. Consistency and fluency are descriptive only. The cuts (relevance $\geq$4 and $\geq$5, coherence $\geq$4 and $\geq$3, consistency $\geq$5, fluency $\geq$5) %
were fixed from the expert score distribution alone. A pilot on 3 articles $\times$ 16 summaries with two judges (96 calls)  %
showed that 1,400 of the 1,600 summaries are lowercased and tokenized by the source data's preprocessing, which the experts ignored but the first prompt's ``capitalization errors'' clause led judges to penalize%
. One sentence was added to the system prompt (the preprocessing note in Appendix~\ref{app:prompts}), and the pilot was re-run. SDP was not computed on either pilot, because two judges and 48 items are below the estimator's minimums%
.

\subsection{Dual-order protocol}\label{app:dualorder}
Every pairwise item is judged twice, with the responses swapped, because the six judges flip their verdict on 12--23\% of MT-Bench items%
\ and 16--33\% of MultiPref items%
. For Cohen's $\kappa$ (Table~\ref{tab:data_gap}) the two verdicts are collapsed to one label: the shared verdict if they agree, and ``tie'' if they disagree. In the ties-dropped mode an item leaves a rater pair whenever either member's label is a tie or missing; this covers judge order flips and the drawn human rater's own tie. The drop is pairwise, so each $\kappa$ pair is computed on its own items. In the ties-kept mode, ties and missing verdicts form a third class%
; the pairwise gaps then shrink to 0.15--0.23 but stay positive%
. For SDP, the single-order estimator uses one randomly chosen order's verdict per judge and item, so judges produce no ties (Appendix~\ref{app:estimators}).

\subsection{Judge prompts}\label{app:prompts}
Figure~\ref{fig:prompts} gives the system and user prompts for pairwise (MT-Bench, MultiPref) and pointwise (SummEval) judging.

\end{document}